\documentclass{article}
\usepackage[T1]{fontenc}
\usepackage{preprint,times}
\usepackage{amsmath,amsfonts,bm}

\def\eqref#1{equation~\ref{#1}}
\def\1{\bm{1}}

\DeclareMathAlphabet{\mathsfit}{\encodingdefault}{\sfdefault}{m}{sl}
\SetMathAlphabet{\mathsfit}{bold}{\encodingdefault}{\sfdefault}{bx}{n}

\usepackage{hyperref}
\usepackage{url}
\usepackage{booktabs}
\usepackage{multirow}
\usepackage{amsmath,amssymb}
\usepackage{graphicx}
\usepackage{wrapfig}
\usepackage{xcolor}
\usepackage{colortbl}
\usepackage{tikz}
\usetikzlibrary{arrows.meta,positioning,fit,backgrounds,calc}

\newcommand{\method}{\textsc{CineLong}}

\title{\method{}: Consistent Long-Horizon Multi-Shot Audio-Visual Generation}

\author{%
  \parbox[t]{\dimexpr\textwidth-2\tabcolsep\relax}{%
    \centering\bfseries
    Minghong Cai\textsuperscript{1}, Zhenhao Yang\textsuperscript{2},
    Kaixin Ding\textsuperscript{2}, Xiao Fu\textsuperscript{1},
    Peiwen Sun\textsuperscript{1}, Yilei Jiang\textsuperscript{1},\\
    Yuang Ai\textsuperscript{1}, Jiadi You\textsuperscript{2},
    Xuyuan Xiong\textsuperscript{2}, Kaiqi Liu\textsuperscript{3},
    Chuang Yu\textsuperscript{1}, Xiangyu Yue\textsuperscript{1}\\[3pt]
    \normalfont\small
    \textsuperscript{1}The Chinese University of Hong Kong\quad
    \textsuperscript{2}The University of Hong Kong\quad
    \textsuperscript{3}Peking University\\[2pt]
    \hypersetup{hidelinks}%
    \href{mailto:minghongcai@link.cuhk.edu.hk}{\texttt{minghongcai@link.cuhk.edu.hk}}\quad
    \href{mailto:xyyue@ie.cuhk.edu.hk}{\texttt{xyyue@ie.cuhk.edu.hk}}%
  }%
}

\newcommand{\hthree}{MiniMax-H3}
\newcommand{\dataset}{\textsc{CineLong-709K}}
\newcommand{\bench}{\textsc{CineLong-Bench}}

\newcommand{\hcell}[1]{\begin{tabular}[c]{@{}c@{}}#1\end{tabular}}

\begin{document}
\maketitle

\begin{figure}[!ht]
\centering
\includegraphics[width=\textwidth]{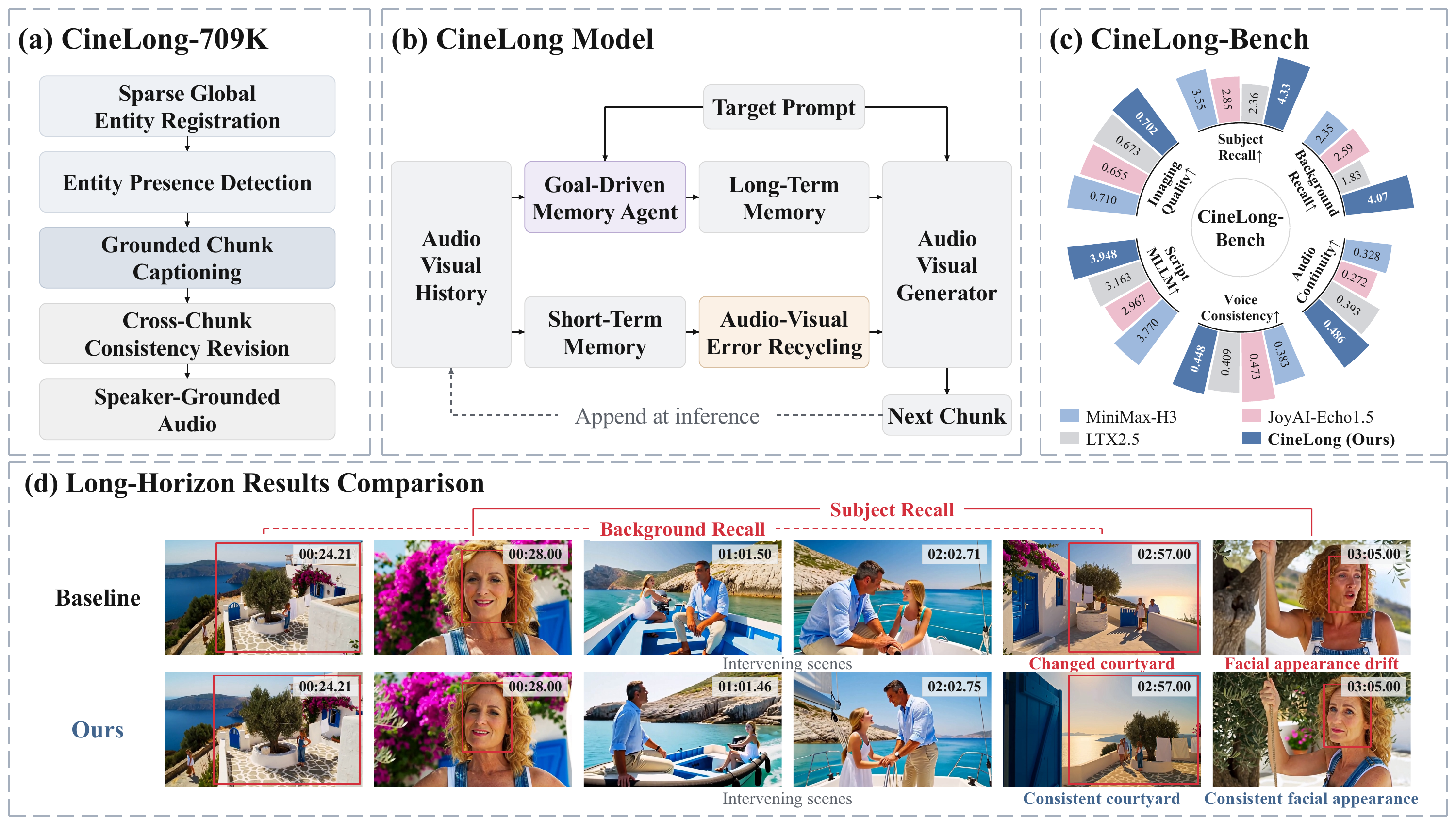}
\vspace{-10pt}
\caption{\textbf{\method{} for long-horizon audio-visual generation.} (a) Global-to-local annotation. (b) Long- and short-term memory with goal-driven selection and error recycling. (c) Bar lengths are normalized to the highest score shown for each metric; labels show raw scores. (d) Subject and background recall. \url{https://cinelong.github.io/project}}
\label{fig:teaser}
\end{figure}

\begin{abstract}
Generating coherent long-form audio-visual narratives requires preserving character and scene identities while maintaining the continuity of motion and sound across shots. This calls for training data annotations that connect local events across a narrative and a memory mechanism that retrieves useful context from an expanding, imperfect generation history. To this end, we construct \textbf{\dataset{}}, a long-video dataset comprising 708,794 videos totaling approximately 20k hours, with individual sequences lasting up to 148 seconds. Its global-to-local annotations link persistent identities to local events, dialogue, and cross-chunk dependencies. Building on this dataset, we propose \textbf{\method{}}, a framework for long-horizon audio-visual generation that combines long-term memory for recalling characters, voices, and scenes with short-term memory for continuing ongoing actions and speech. At inference, a Goal-Driven Memory Agent (GDMA) uses the target prompt to select relevant historical chunks and the most useful keyframe within each of their shots, retaining the associated audio as context. To improve robustness, Audio-Visual Error Recycling (AVER) introduces model-derived visual and acoustic errors into memory during training. On \bench{}, \method{} outperforms existing baselines in subject and background recall, cross-chunk audio continuity, and script adherence, while maintaining competitive visual quality.
\end{abstract}

\section{Introduction}

Recent video diffusion transformers and joint audio-visual generators synthesize detailed scenes with synchronized sound \citep{peebles2023dit,blattmann2023videoldm,hacohen2026ltx2,minimax2026h3}. The next frontier is long-form audio-visual storytelling, where characters leave and return, locations are revisited, and conversations unfold across many shots. Such narratives demand long-range consistency, so that a returning character keeps the same face and voice (Figure~\ref{fig:teaser}~(d)), and short-range continuity, so that ongoing motion and speech flow across shot boundaries. Since the cost of single-pass generation grows rapidly with duration, a practical route is to generate such narratives as a long-horizon process, with each multi-shot chunk conditioned on what came before. Coherence in this regime requires two ingredients that existing work largely lacks: training annotations that connect local events across an entire narrative, and a memory mechanism that retrieves useful context from an ever-growing, error-prone generation history.

Such annotations are hard to obtain because long videos are locally dense yet globally entangled: each chunk packs several shots, actions, lines, and sounds, while characters return after long absences and utterances cross chunk boundaries. Per-shot annotation \citep{wang2023videofactory} is accurate but isolated, so returning characters may be renamed and continuing utterances fragmented. Recent cinematic datasets add sequence-level character and scene lists \citep{chen2026cinedance}, but caption in a single pass, leaving omissions and contradictions unchecked and cross-chunk dependencies unrecorded. Long-horizon generation needs annotation that is locally precise yet globally aware.

On the modeling side, the key question is what to remember, since conditioning on the entire growing history is costly and buries the few observations that matter. Prior methods keep recent frames, compressed histories, or keyframe banks \citep{henschel2024streamingt2v,zhang2025framepack,li2025storymem}, route history by the current generation state \citep{longliverag2026,layerrecall2026}, or carry speaker cues across shots \citep{unityshots2026,echovideo15_2026}. Yet useful history is target-dependent: the target prompt already states what is needed, such as a character who returns after several scenes and is thus absent from the recent window. History is also imperfect: the model conditions on its own outputs, so visual and acoustic errors accumulate across chunks. Error recycling mitigates this for video \citep{wang2025svi} but leaves the equally error-prone generated audio unaddressed.

To address both gaps, we present \textbf{\method{}}, which couples a long-video annotation paradigm with a goal-driven audio-visual memory. For data, our global-to-local annotation paradigm (Figure~\ref{fig:teaser}~(a)) registers persistent characters, objects, and scenes in a global pass, captions each chunk shot by shot against this registry, revises the captions at the sequence level to correct contradictions such as mislabeled identities, and finally attaches dialogue bound to registered speakers, together with ambience and music, marking utterances that continue across chunks, yielding \textbf{\dataset{}}, with 708,794 videos totaling approximately 20k hours and individual sequences lasting up to 148 seconds. For modeling, \method{} pairs long-term memory (LTM), which recalls characters, voices, and scenes from keyframes and audio of selected past chunks, with short-term memory (STM), which continues ongoing actions and speech from the audio-visual tail of the preceding chunk (Figure~\ref{fig:teaser}~(b)). At inference, a Goal-Driven Memory Agent (GDMA) fills LTM by using the target prompt to select relevant chunks and the most informative keyframe in each of their shots, along with the associated audio. During training, Audio-Visual Error Recycling (AVER) injects model-derived visual and acoustic residuals into STM so that the generator learns to tolerate its own imperfect history.

Our contributions are summarized as follows:
\begin{list}{\labelitemi}{%
  \settowidth{\labelwidth}{\labelitemi}%
  \setlength{\leftmargin}{\dimexpr\labelwidth+\labelsep\relax}%
  \setlength{\topsep}{0pt}\setlength{\partopsep}{0pt}%
  \setlength{\parskip}{0pt}\setlength{\parsep}{0pt}\setlength{\itemsep}{0pt}%
}
\item We propose \method{}, a long-horizon audio-visual generation framework that couples long-term memory for recalling characters, voices, and scenes with short-term memory for continuing ongoing actions and speech.
\item We design two key components for \method{}: the Goal-Driven Memory Agent (GDMA), which selects target-relevant chunks and per-shot keyframes together with their audio at inference, and Audio-Visual Error Recycling (AVER), which trains the generator to tolerate its own imperfect history in both video and audio modalities.
\item We construct \dataset{}, comprising 708,794 videos (about 20K hours), through a global-to-local annotation paradigm with cross-chunk revision, yielding audio-visual annotations that are precise within each chunk, consistent across chunks, and explicit about cross-chunk dependencies. We further introduce \bench{}, 30 cinematic scripts for evaluating long-horizon coherence.
\item Extensive experiments on \bench{} show that \method{} outperforms seven video-only and audio-visual baselines, improving subject recall from 3.55 to 4.33, background recall from 3.60 to 4.07, and audio continuity from 0.393 to 0.486 over the strongest baseline on each metric, while achieving the highest score for MLLM-judged script semantics and competitive visual quality (Figure~\ref{fig:teaser}~(c)).
\end{list}

\section{Related Work}

\noindent\textbf{Long video generation.}
StreamingT2V introduces short-term conditioning and a long-term appearance anchor for autoregressive video extension \citep{henschel2024streamingt2v}. CausVid distills a bidirectional diffusion model into a causal generator for low-latency streaming \citep{yin2025causvid}, while FramePack compresses historical frames according to their importance within a fixed context budget \citep{zhang2025framepack}. DiTCtrl enables coherent multi-prompt generation through attention sharing \citep{cai2025ditctrl}. For narrative consistency, StoryMem conditions successive shots on a dynamically updated keyframe bank \citep{li2025storymem}, while TetherMem separates subject and scene queries, routing them over the history retrieved by LongLive-RAG \citep{longliverag2026}, to balance identity preservation with scene progression \citep{tethermem2026}. Stable Video Infinity (SVI) further introduces error-recycling fine-tuning to improve robustness to imperfect generated context \citep{wang2025svi}. However, these approaches do
not jointly retrieve visual and acoustic evidence for long-horizon audio-visual generation. Our work
uses a Goal-Driven Memory Agent to retain the associated audio in long-term memory alongside short-term audio-visual context to support both distant recall and immediate continuation.

\noindent\textbf{Joint audio-video generation.}
JavisDiT introduces hierarchical spatiotemporal priors to synchronize jointly generated video and audio \citep{liu2025javisdit}. LTX-2 couples asymmetric audio and video streams through bidirectional cross-attention \citep{hacohen2026ltx2}, while MiniMax-H3 supports native multi-shot generation with jointly generated audio and multimodal conditioning \citep{minimax2026h3}. MAVIN introduces boundary-aware attention and identity-aware propagation for controllable multi-shot audio-visual narratives \citep{liu2026mavin}. UnityShots combines gated long- and short-term visual memory with a reference speaker token to maintain cross-shot consistency \citep{unityshots2026}, while JoyAI-Echo1.5 aggregates historical visual evidence and speaker cues from full-shot audio for persistent appearance and voice identity \citep{echovideo15_2026}. While these models advance cross-shot consistency, selecting useful context in history are still central challenges for long-horizon generation. Our work combines goal-driven historical selection with long-term memory containing keyframes and associated chunk audio, while short-term memory preserves recent motion and
acoustic state.

\section{Data Construction}
\label{sec:data}

\subsection{\dataset{} Dataset}
\label{sec:training_data}

\begin{figure*}[t]
\centering
\includegraphics[width=\textwidth]{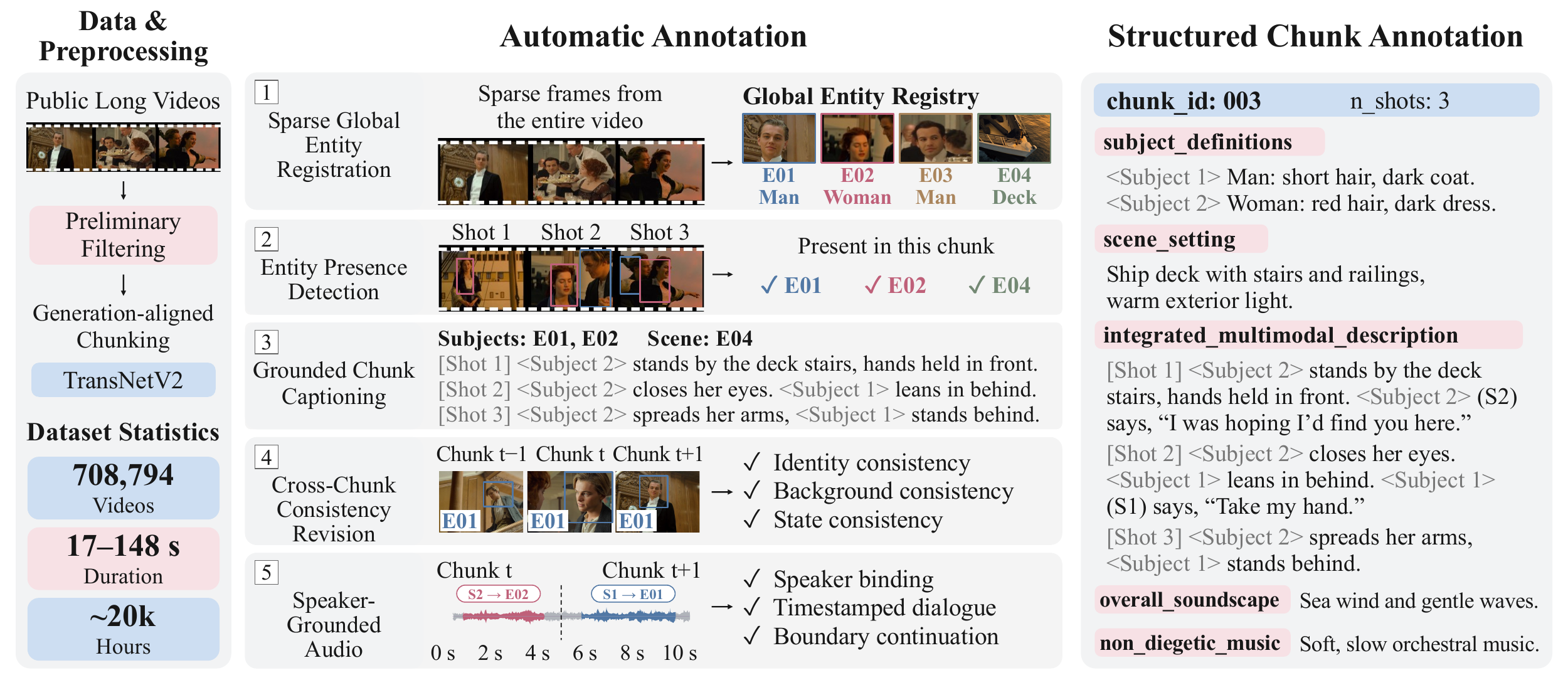}
\vspace{-10pt}
\caption{\textbf{Data construction pipeline of \dataset{}.} Global registration builds a shared entity registry that anchors per-chunk presence grounding and captioning; sequence-level revision then reconciles captions across chunks, and a final stage binds each line of dialogue to a registered character and places it in the shots it occupies.}
\label{fig:dataset_structure}
\end{figure*}

Long-video generation requires annotations that both ground local events and keep identities consistent across distant shots. We construct \dataset{} through a \emph{global-to-local annotation pipeline with cross-chunk revision}. As shown in Figure~\ref{fig:dataset_structure}, a shared entity registry guides per-chunk descriptions, which are then revised against the complete sequence, and each line of dialogue is finally bound to a registered speaker.

\noindent\textbf{Data sources and chunking.}
We collect source videos from public datasets, including Condensed Movies \citep{bain2020condensed}, Short-Films~20K \citep{ghermi2026longstoryshort}, and OpenHumanVid \citep{li2025openhumanvid}, as well as publicly available videos from online platforms such as YouTube. After filtering, \dataset{} contains 708,794 videos ranging from 17 to 148 seconds (about 102 seconds on average), totaling roughly 20K hours. We first detect shot boundaries with TransNetV2 \citep{soucek2020transnetv2}, then randomly partition each video into consecutive, non-overlapping temporal chunks. For each chunk, we record the shots it overlaps and their temporal extents within the chunk. Each chunk corresponds to one generation step and can span multiple shots; chunk boundaries need not coincide with shot boundaries. We therefore also record whether each chunk opens on a cut or carries over the last shot of the preceding chunk. The chunks average 16.8 seconds and 4.6 shots, while their temporal ordering preserves character re-entry and actions or utterances that continue across chunks. Benchmark source sequences are excluded before training-data construction. Annotation fields and filtering details are provided in Appendix~\ref{app:data_details}.

\noindent\textbf{Audio-visual quality filtering.}
We estimate optical flow with RAFT \citep{teed2020raft} to identify and discard near-static candidate segments. We further filter candidates using perceptual quality thresholds for both modalities, assessing visual aesthetics with the improved aesthetic predictor \citep{schuhmann2022aesthetic} and audio quality with Audiobox-Aesthetics \citep{tjandra2025audioboxaesthetics}. {We also remove clips whose audio and video are poorly synchronized, as rated by an audio-visual model (Qwen2.5-Omni-3B \citep{xu2025qwen25omni}) that watches each clip with its audio.}

\noindent\textbf{Stage 1: Sparse global entity registration.}
Qwen3.6-27B \citep{qwen2026qwen36} processes sparsely sampled frames from the full video and registers people, objects, and scenes, each with a canonical ID and concise attributes. Recurring entities are thus referenced through the same registry entry in every chunk rather than described independently.

\noindent\textbf{Stages 2--3: Local grounding and captioning.}
For each chunk, Qwen3.6-27B matches visible entities to the registry and records their states and relations in a presence table. The same model then captions the chunk shot by shot from its video frames, conditioned on the presence table and the registry. The caption opens with the visual style of the video (e.g., live action or animation, color palette, lighting) and describes shot framing, visible actions and expressions, and camera motion, with each entity referred to by its registry tag (e.g., \texttt{\textless{}Subject $N$\textgreater{}}) and cut times taken from the shot boundaries detected by TransNetV2 \citep{soucek2020transnetv2}. Decoupling grounding from captioning separates entities registered across the full video from those visible in the current chunk, discouraging captions that mention registered but absent entities.

\noindent\textbf{Stage 4: Cross-chunk revision.}
A sequence-level pass revisits the ordered captions together with the registry and presence tables. It merges registry IDs that refer to the same person, corrects mislabeled identity tags and scene inconsistencies, and separates genuine state changes (e.g., a change of clothing) from contradictory descriptions.

\noindent\textbf{Stage 5: Speaker-grounded audio.}
WhisperX \citep{bain2023whisperx} locates the actual speech and transcribes it into timestamped sentences, and Qwen3-Omni-30B-A3B \citep{xu2025qwen3omni} describes the voice of each speaker as well as the ambience, sound effects, and music of each chunk. A dedicated cross-modal binding call to the same model then assigns each sentence to a registered character from the audio-visual chunk, the registry, the shot-level captions, and the voice descriptions. Sentences that match no character are labeled unknown. Each sentence is bound by its timestamps to the shots it occupies, and a sentence cut by a boundary is split across the adjacent captions with a continuation cue. Dialogue is thus tied to the same persistent identities as the visual annotations and remains continuous across shot and chunk boundaries.

\subsection{\bench{}}
\label{sec:benchmark}

\bench{} evaluates long-horizon audio-visual generation with character re-entry, voice consistency, and cross-chunk continuation. It contains 30 cinematic scripts, each organized into 10 consecutive generation chunks, yielding 300 chunks and approximately 144 seconds per generated chain. The scripts include scene transitions, returning characters, and cross-boundary dialogue or ambience. All benchmark source sequences are excluded before training-data construction.

\section{\method{}}
\label{sec:method}

\begin{figure*}[t]
\centering
\input{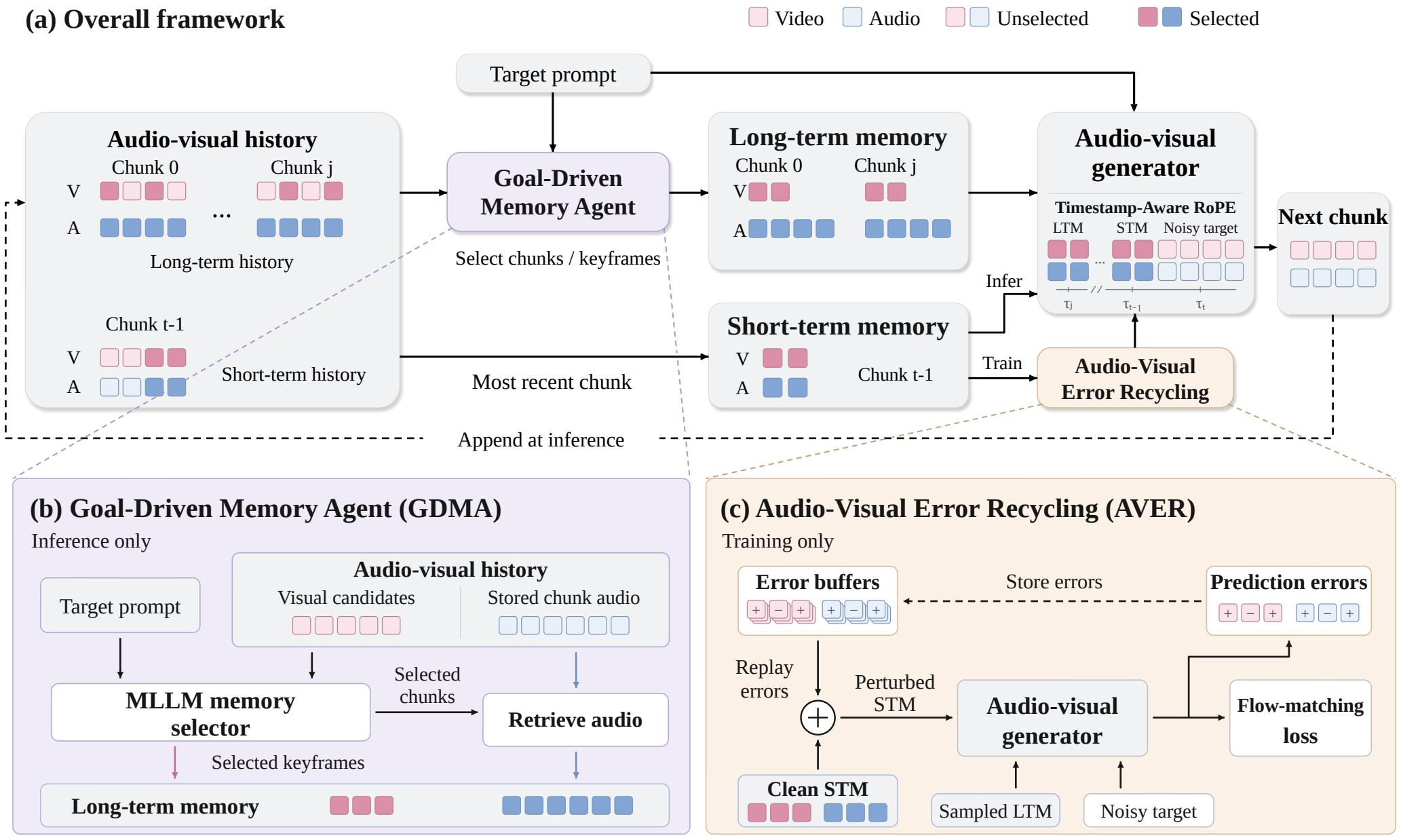}
\vspace{-10pt}
\caption{\textbf{Overview of \method{}.} (a) The generator conditions on the target prompt, long-term memory (LTM) of selected historical chunks, and short-term memory (STM) from the preceding chunk; LTM is randomly sampled in training and selected by GDMA at inference. (b) GDMA selects chunks and per-shot keyframes according to the target prompt, together with their audio. (c) During training, AVER replays audio-visual prediction errors into STM.}
\label{fig:overview}
\end{figure*}

Building on \dataset{} (Section~\ref{sec:data}), we propose \method{}, a framework for coherent long-form audio-visual generation that recalls characters, voices, and scenes from distant history while continuing ongoing motion and speech. As shown in Figure~\ref{fig:overview}, Section~\ref{sec:formulation} first formulates the problem. Section~\ref{sec:memory_bank} introduces the long- and short-term audio-visual memory that conditions the generator. Section~\ref{sec:harness} presents the Goal-Driven Memory Agent (GDMA), which selects long-term memory at inference, and Section~\ref{sec:error_replay} describes Audio-Visual Error Recycling (AVER), which makes the generator robust to imperfect history during training.

\subsection{Problem Formulation}
\label{sec:formulation}

Let $Y_t=(V_t,A_t)$ denote the $t$-th multi-shot chunk with aligned video and audio, $p_t$ its target prompt, and $\mathcal H_t=\{Y_0,\ldots,Y_{t-1}\}$ the history. Conditioning on the full history $\mathcal H_t$ is computationally infeasible due to the quadratic growth of attention cost with $t$, yet truncating it undermines cross-shot consistency. We therefore approximate it with two memories:
\begin{equation}
 p_\theta(Y_t\mid p_t,\mathcal H_t)
 \approx p_\theta(Y_t\mid p_t,\mathcal M_t^{\mathrm L},\mathcal M_t^{\mathrm S}),
 \label{eq:memory_conditioning}
\end{equation}
where the long-term memory (LTM) $\mathcal M_t^{\mathrm L}$ holds evidence from a set $\mathcal S_t$ of at most $K$ chunks selected from the history, and the short-term memory (STM) $\mathcal M_t^{\mathrm S}$ holds the audio-visual information of the most recent chunk $Y_{t-1}$. At inference, each generated chunk $\hat Y_t$ is appended to the history, so subsequent chunks are conditioned on the model's own, possibly imperfect, outputs.

We build on a audio-visual Diffusion Transformer~\citep{peebles2023dit} operating on the video and audio latents $x_t=(x_t^v,x_t^a)$ of $Y_t$ with the flow-matching objective \citep{lipman2022flow}.

\subsection{Long- and Short-Term Audio-Visual Memory}
\label{sec:memory_bank}

As shown in Figure~\ref{fig:overview}~(a), we split the history into two complementary memories: LTM draws sparse keyframes and full audio from selected distant chunks to recall characters, voices, and scenes, while STM keeps a dense tail of the most recent chunk to continue the motion and speech in progress. Both are injected via in-context conditioning~\citep{tan2024ominicontrol,cai2026videocanvas}: memory latents are concatenated with the noisy target tokens into a single sequence, so the generator attends to them jointly through its existing self-attention without extra modules.

\noindent\textbf{Long-Term Memory.}
LTM is $\mathcal M_t^{\mathrm L}=\{m_j\}_{j\in\mathcal S_t}$, where each selected chunk $j$ contributes $m_j=(\{k_{j,s}\}_{s=1}^{S_j},a_j,\tau_j)$, consisting of one keyframe $k_{j,s}$ for each of its $S_j$ shots, the full chunk audio $a_j$, and its timestamps $\tau_j$. Per-shot keyframes preserve every camera view of a character or location at low token cost, while the full audio retains voices, ambience, and music. During training, we sample $\mathcal S_t$ uniformly from the history, with random frames per shot, so that the generator learns to use arbitrary, noncontiguous evidence. At inference, the historical chunks and their per-shot keyframes are selected by GDMA based on the target prompt $p_t$ (Section~\ref{sec:harness}).

\noindent\textbf{Short-Term Memory.}
LTM cannot convey the motion or speech in progress at a chunk boundary. STM therefore keeps a dense, temporally aligned audio-visual tail of the preceding chunk:
\begin{equation}
 \mathcal M_t^{\mathrm S}=\left(x_{t-1}^v[-L_{\mathrm{STM}}^v:],\,
                         x_{t-1}^a[-L_{\mathrm{STM}}^a:]\right),
 \label{eq:boundary_state}
\end{equation}
where $L_{\mathrm{STM}}^v$ and $L_{\mathrm{STM}}^a$ denote the numbers of retained video and audio latent frames. STM serves only as a conditioning input and does not enforce visual continuity, so the generator can still start a new shot when the target prompt calls for a cut.

\noindent\textbf{Timestamp-Aware RoPE.}
To distinguish memory from target tokens within one sequence, we propose Timestamp-Aware RoPE (TA-RoPE), which sets the temporal RoPE indices~\citep{su2024roformer} of video and audio tokens by their timestamps. Target tokens take the timestamps of chunk $t$, STM tokens those immediately preceding it, and LTM tokens their own timestamps in $\tau_j$. The resulting offsets reflect temporal distance, so STM is treated as the adjacent past to continue and LTM as distant evidence to recall.

\subsection{Goal-Driven Memory Agent}
\label{sec:harness}
\label{sec:router}
\label{sec:reduction}

Deciding what enters LTM is difficult, as the history grows without bound and the observations a target needs may lie arbitrarily far in the past. Existing memory banks maintain a fixed-size buffer updated during generation~\citep{li2025storymem}, permanently discarding evicted observations, so a character returning after several scenes cannot be recalled. We instead retain the full history and let GDMA retrieve from it on demand, using the target prompt as the goal to select both which chunks enter LTM and which frame represents each of their shots (Figure~\ref{fig:overview}~(b)).

\noindent\textbf{Candidate construction.}
When a chunk enters the history, we build a compact candidate set $\mathcal C_{j,s}$ for each of its shots by removing near-duplicate frames (CLIP-L~\citep{radford2021clip}) and low-quality ones (HPSv3~\citep{hpsv3_2026}). Keeping multiple views per shot lets the same shot supply different evidence for different targets.

\noindent\textbf{Goal-driven selection.}
Given the target prompt $p_t$ and all shot-indexed candidates, an MLLM memory selector reasons about character appearance and visibility, scene layout and viewpoint, and target-relevant objects. It scores the relevance of each historical chunk and, for every shot of the selected chunks, picks the frame that best matches the prompt, since the highest-quality frame may not show the face, prop, or viewpoint the prompt requests:
\begin{equation}
 \bigl(\mathcal S_t,\{k_{j,s}\}\bigr)=\mathrm{MLLM}\bigl(p_t,\{\mathcal C_{j,s}\}_{j<t}\bigr),
 \label{eq:routing_action}
\end{equation}
where $\mathcal S_t$ holds the top-$K$ scoring chunks and $k_{j,s}\in\mathcal C_{j,s}$ is the keyframe for shot $s$ of chunk $j\in\mathcal S_t$. GDMA fills LTM with these keyframes and the full audio and timestamps of their chunks. As a training-free module, it plugs directly into the generator and keeps characters, voices, and scenes consistent throughout long-horizon generation, even after long absences.

\subsection{Audio-Visual Error Recycling}
\label{sec:error_replay}

Training conditions on ground-truth history, whereas inference conditions on generated history whose visual and acoustic errors accumulate across chunks. Inspired by SVI~\citep{wang2025svi}, which recycles prediction errors for video, we further introduce Audio-Visual Error Recycling (AVER), which injects the model's own video and audio errors into both the target chunk's inputs and STM during training (Figure~\ref{fig:overview}~(c)):
\begin{equation}
 \widetilde x_{\mathrm{STM}}^q=x_{\mathrm{STM}}^q+b_q\,e_q,\quad b_q\sim\operatorname{Bernoulli}(p_q),\ q\in\{v,a\},
 \label{eq:av_replay}
\end{equation}
where $e_q$ is a recycled prediction residual of modality $q$. The generator thus learns to continue from imperfect audio-visual history, making it more robust in long-horizon generation.

\section{Experiments}
\label{sec:experiments}

We introduce \mbox{\bench{}} to fill a gap in the evaluation of native multi-shot audio-visual generation: jointly assessing cross-chunk consistency, script adherence, and audio-visual quality. We first compare against existing audio-visual generation methods (Section~\ref{sec:main_results}), then ablate long- and short-term memory, goal-driven memory agent, and audio-visual error recycling (Section~\ref{sec:ablation}).

\subsection{Experimental Setup}
\label{sec:experimental_setup}

\paragraph{Baselines.}

We compare against two groups of baselines on our \bench{}: video-only multi-shot generators, ShotStream \citep{luo2026shotstream} and StoryMem \citep{li2025storymem}; and joint audio-visual generators, JavisDiT++ \citep{liu2026javisdit++}, LTX2.3 and LTX2.5 \citep{hacohen2026ltx2}, JoyAI-Echo1.5 \citep{echovideo15_2026}, and MiniMax-H3 \citep{minimax2026h3}. Each baseline is extended to the full horizon with its own continuation mechanism and otherwise uses its native inference settings. Appendix~\ref{app:evaluation} gives the details. \method{} is fine-tuned from the publicly released \hthree{} (33B) on \dataset{} with LoRA (rank 128, 0.6B trainable parameters), with the backbone frozen. \method{} generates at 480$\times$832 and 24\,fps with 50 denoising steps, using the LTM budget and STM length stated in Appendix~\ref{app:memory_implementation}.

\paragraph{Metrics.}
We group metrics by the claim they test. \emph{Cross-shot consistency}, the target of our memory design, checks whether characters, locations, voices, and audio persist across shots. Subject Recall (SBR) and Background Recall (BGR) are 1--5 scores from a VLM judge on characters and locations that return after an absence; Voice Consistency (VC) is the speaker-embedding similarity between shots of the same speaker; and Audio Continuity (AC) is the LAION-CLAP similarity across chunk seams \citep{wu2023laionclap}. {At the same seams, Loudness Jump (LJ) is the level difference between the 0.5\,s before and after the seam, and Silence Gap (SG) is the duration of the drop-out straddling the seam, both lower-is-better.} \emph{Script adherence} covers four metrics. MLLM-judged Script Semantics (S-MLLM) measures how well each generated chunk follows the high-level semantics of its script using an MLLM. Cut F1@0.5\,s measures how closely detected cuts match scripted cut times. Speech Recall (SPR) measures how much scripted dialogue is spoken, and CLIP measures frame--text alignment. \emph{Intra-shot quality} is measured by VBench Imaging Quality (IQ), Subject Consistency (SBC), and Background Consistency (BGC) \citep{huang2024vbench}, and by LSE-C \citep{prajwal2020wav2lip}, computed with SyncNet \citep{chung2016syncnet}, for lip synchronization. See Appendix~\ref{app:evaluation} for details.

\subsection{Main Results}
\label{sec:main_results}

\begin{table*}[t]
\centering
\caption{\textbf{Main comparison on \bench{}.} \textbf{Bold}: best. \underline{Underline}: second best. $\dagger$: video-only. --: not applicable. Full metrics are reported in Table.~\ref{tab:external-1}.}
\label{tab:main_results}
\label{tab:external}
\resizebox{\textwidth}{!}{%
\begin{tabular}{l cccccc cccc c}
\toprule
& \multicolumn{6}{c}{\textbf{Cross-shot Consistency}}
& \multicolumn{4}{c}{\textbf{Script Adherence}}
& \multirow{2}{*}{\textbf{LSE-C$\uparrow$}} \\
\cmidrule(lr){2-7}\cmidrule(lr){8-11}
\textbf{Method}
& \shortstack{BGR$\uparrow$}
& \shortstack{SBR$\uparrow$}
& \shortstack{VC$\uparrow$}
& \shortstack{AC$\uparrow$}
& \shortstack{{LJ$\downarrow$}}
& \shortstack{{SG$\downarrow$}}
& \shortstack{S-MLLM$\uparrow$}
& \shortstack{Cut F1$\uparrow$}
& \shortstack{SPR$\uparrow$}
& \shortstack{CLIP$\uparrow$}
& \\
\midrule
ShotStream$^\dagger$ \citep{luo2026shotstream}
& 2.83 & 2.86 & -- & -- & -- & --
& 1.737 & -- & -- & 0.247
& -- \\
StoryMem$^\dagger$ \citep{li2025storymem}
& \underline{3.60} & 2.98 & -- & -- & -- & --
& 2.578 & -- & -- & 0.268
& -- \\
\midrule
JavisDiT++ \citep{liu2026javisdit++}
& 1.89 & 2.56 & 0.344 & 0.282 & {11.52} & {\underline{0.053}}
& 1.763 & -- & 0.034 & 0.265
& 0.74 \\
LTX2.3 \citep{hacohen2026ltx2}
& 2.01 & 3.12 & 0.328 & \underline{0.393} & {9.59} & {0.104}
& 2.326 & -- & 0.906 & 0.259
& 2.22 \\
LTX2.5 \citep{hacohen2026ltx2}
& 1.83 & 2.36 & 0.409 & \underline{0.393} & {9.97} & {0.091}
& 3.163 & 0.108 & 0.974 & 0.260
& 2.57 \\
JoyAI-Echo1.5 \citep{echovideo15_2026}
& 2.59 & 2.85 & \textbf{0.473} & 0.272 & {\underline{9.57}} & {0.071}
& 2.967 & 0.126 & 0.971 & 0.266
& 2.44 \\
MiniMax-H3 \citep{minimax2026h3}
& 2.35 & \underline{3.55} & 0.383 & 0.328 & {11.10} & {0.074}
& \underline{3.770} & \textbf{0.915} & \underline{0.985} & \underline{0.271}
& \underline{2.59} \\
\rowcolor{gray!15}
\method{} (Ours)
& \textbf{4.07} & \textbf{4.33} & \underline{0.448} & \textbf{0.486} & {\textbf{7.55}} & {\textbf{0.031}}
& \textbf{3.948} & \underline{0.893} & \textbf{0.993} & \textbf{0.277}
& \textbf{2.66} \\
\bottomrule
\end{tabular}}
\end{table*}

\paragraph{\method{} leads in long-range recall and audio continuity.}
\method{} surpasses all other methods on Background Recall, Subject Recall, Audio Continuity{, Loudness Jump, and Silence Gap}, and ranks second on Voice Consistency after JoyAI-Echo1.5 (Table~\ref{tab:main_results}). Compared with MiniMax-H3, which shares our backbone, \method{} improves all {six} cross-shot
metrics, most notably Background Recall (2.35 to 4.07) and Audio Continuity (0.328 to 0.486), {and its smaller Loudness Jump and Silence Gap at chunk seams (7.55\,dB and 0.031\,s, against 11.10\,dB and 0.074\,s) show that its audio continues without abrupt level changes or drop-outs.} {To conclude, the two memories contribute complementary parts of these gains: LTM recovers returning characters and locations, and STM keeps the audio continuous across chunk seams.}

\paragraph{Consistency does not come at the expense of script adherence or per-shot quality.}
\method{} achieves the best S-MLLM, Speech Recall, and CLIP Score, and the second-best Cut F1,
showing that it follows the requested content, dialogue, and shot boundaries. For intra-shot
quality, it achieves the best lip synchronization (LSE-C) (Table~\ref{tab:main_results}) and
the best subject and background consistency among audio-visual methods, with Imaging Quality
close to the best (Table~\ref{tab:external-1} in the appendix). The video-only ShotStream
achieves higher VBench scores but has the lowest S-MLLM.

\paragraph{{Longer horizons.}}
{To test memory under harder conditions, we build a supplementary benchmark of 15 original scripts in 5 domains with chains of 20 and 30 chunks (288--431\,s). Characters and locations return 115 times after absences of 72--359\,s, and 75 of these absences exceed the longest training video (148\,s). On these chains, StoryMem, the strongest baseline in Background Recall on \bench{}, falls from 3.60 to 2.10, and no baseline exceeds 2.32. \method{} stays at 3.91, and its Subject Recall remains 4.67 even for absences of 288--359\,s (Appendix~\ref{app:supp_bench}, Table~\ref{tab:supp_bench}).}

\begin{wrapfigure}[8]{r}{0.40\linewidth}
\vspace{-14pt}
\centering
\includegraphics[width=\linewidth]{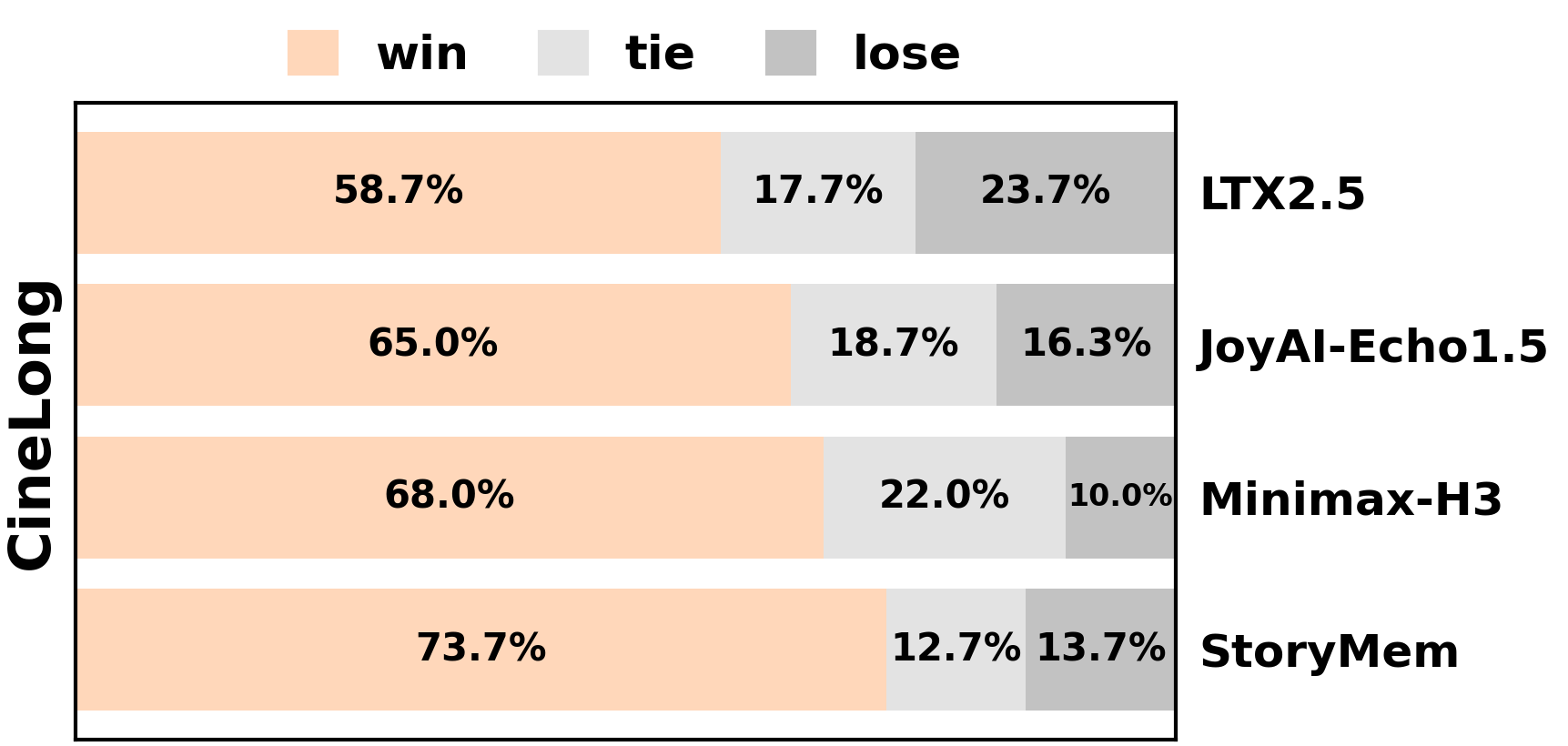}
\vspace{-18pt}
\caption{Pairwise human preference.}
\label{fig:user_study}
\vspace{-12pt}
\end{wrapfigure}

\paragraph{User Study.}
We ran a user study with 20 participants,
who together judged about 1200 pairwise video comparisons (Figure~\ref{fig:user_study}).
\method{} is preferred over LTX2.5, JoyAI-Echo1.5, {\hthree{},} and StoryMem in 58.7\%, 65.0\%, {68.0\%,} and 73.7\% of judgments, and loses in only 23.7\%, 16.3\%, {10.0\%,} and 13.7\%, respectively.
These results demonstrate a consistent human preference for \method{}, highlighting its advantage in overall perceived audio-visual quality.

\begin{figure}[t]
\centering
\includegraphics[width=\textwidth]{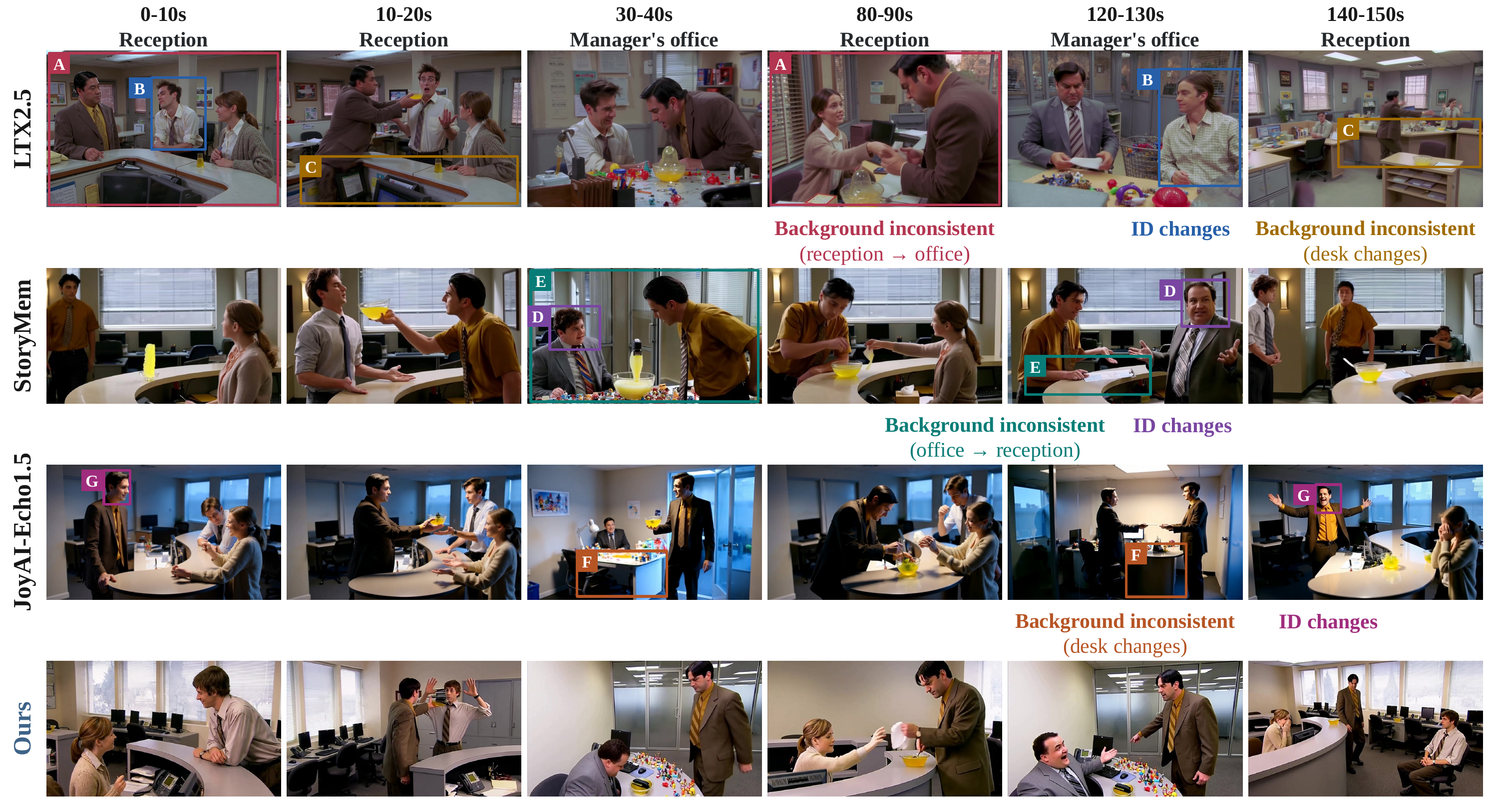}
\vspace{-10pt}
\caption{\textbf{Qualitative comparison.} Columns align shared narrative time bins across four methods. Matching colors and letter tags pair earlier and later regions within each method; captions beneath the frames name the observed inconsistency.}
\label{fig:av_cases}
\vspace{-10pt}
\end{figure}

\paragraph{Qualitative example.}
Figure~\ref{fig:av_cases} displays that all the baselines fail when locations and characters return after a long gap. LTX2.5 alters revisited locations and replaces returning characters (A--C). StoryMem renders one location with another's layout and changes identities (D, E). JoyAI-Echo1.5 regenerates revisited locations with new furniture and lighting and changes characters' clothing (F, G). \method{} keeps returning locations and characters consistent.

\begin{table}[t]
\centering
\caption{\textbf{Ablations on \bench{}.} (a) removes memory from the full model at inference, or also in training for rows marked $\dagger$, (b) changes only the LTM selection policy at inference, and (c) retrains with less recycling. $\dagger$: trained separately with the same data, LoRA configuration, and training schedule. \textbf{Bold}: best, \underline{underline}: second best. Midpoint: the middle frame of each shot. Table~\ref{tab:full_ablation} gives all metrics.}
\label{tab:ablation}
\label{tab:replay_ablation}
\label{tab:selection_ablation}
\setlength{\tabcolsep}{3.5pt}
\resizebox{\linewidth}{!}{%
\begin{tabular}{l cccc cccccc cc c}
\toprule
 & \multicolumn{4}{c}{\textbf{Setting}}
 & \multicolumn{6}{c}{\textbf{Cross-shot Consistency}}
 & \multicolumn{2}{c}{\textbf{Script Adherence}}
 & \multirow{3}{*}{\textbf{LSE-C$\uparrow$}} \\
\cmidrule(lr){2-5}\cmidrule(lr){6-11}\cmidrule(lr){12-13}
 & \hcell{LTM\\chunks} & \hcell{LTM\\frames} & STM & Recycling
 & BGR$\uparrow$ & SBR$\uparrow$ & VC$\uparrow$ & AC$\uparrow$ & {LJ$\downarrow$} & {SG$\downarrow$}
 & S-MLLM$\uparrow$ & Cut F1$\uparrow$ & \\
\midrule
\multicolumn{14}{l}{\textit{(a) Memory at inference} {\textit{and in training}}} \\
{No memory, trained$^\dagger$} & {--} & {--} & {\texttimes} & {--} & {2.14} & {3.68} & {0.376} & {0.332} & {10.92} & {0.067} & {3.920} & {0.826} & {2.61} \\
w/o STM & GDMA & GDMA & \texttimes & A+V & 3.85 & 4.09 & 0.437 & 0.427 & {9.68} & {0.059} & 3.900 & 0.792 & 2.67 \\
{w/o STM, trained$^\dagger$} & {GDMA} & {GDMA} & {\texttimes} & {A+V} & {\underline{3.99}} & {4.11} & {0.443} & {0.432} & {9.69} & {0.050} & {\textbf{4.059}} & {0.893} & {\textbf{2.77}} \\
w/o LTM & -- & -- & \checkmark & A+V & 2.07 & 3.51 & 0.393 & 0.449 & {\textbf{7.05}} & {\textbf{0.017}} & 3.967 & 0.881 & 2.59 \\
{w/o LTM, trained$^\dagger$} & {--} & {--} & {\checkmark} & {A+V} & {2.49} & {3.51} & {0.392} & {0.455} & {\underline{7.50}} & {\underline{0.022}} & {\underline{4.023}} & {\textbf{0.956}} & {2.71} \\
\midrule
\multicolumn{14}{l}{\textit{(b) LTM selection policy}} \\
Recent + Midpoint & Recent & Midpoint & \checkmark & A+V & 2.54 & 3.70 & 0.441 & 0.476 & {7.52} & {0.038} & 3.937 & 0.879 & \underline{2.73} \\
Random + Midpoint & Random & Midpoint & \checkmark & A+V & 3.25 & 4.07 & 0.443 & 0.463 & {7.80} & {0.033} & 3.856 & 0.891 & \underline{2.73} \\
Random + HPSv3 & Random & HPSv3 & \checkmark & A+V & 3.19 & 4.21 & \underline{0.460} & \underline{0.482} & {7.68} & {0.035} & 3.826 & 0.880 & 2.72 \\
GDMA + Midpoint & GDMA & Midpoint & \checkmark & A+V & 3.77 & 4.16 & 0.458 & 0.464 & {7.52} & {0.034} & 3.826 & 0.876 & 2.62 \\
\midrule
\multicolumn{14}{l}{\textit{(c) Error recycling during training}} \\
No Recycling & GDMA & GDMA & \checkmark & None & 3.87 & 4.09 & 0.455 & 0.470 & {8.92} & {0.039} & 3.693 & 0.910 & 2.67 \\
Video-only (VER) & GDMA & GDMA & \checkmark & V & 3.84 & \underline{4.27} & \textbf{0.467} & 0.480 & {8.41} & {0.042} & 3.763 & \underline{0.920} & 2.72 \\
\midrule
\rowcolor{gray!15}
Full (\method{}) & GDMA & GDMA & \checkmark & A+V & \textbf{4.07} & \textbf{4.33} & 0.448 & \textbf{0.486} & {7.55} & {0.031} & 3.948 & 0.893 & 2.66 \\
\bottomrule
\end{tabular}}
\end{table}

\subsection{Ablation Studies}
\label{sec:ablation}

\paragraph{Long- and Short-Term Memory.}
\label{sec:abl_memory}
The two memories are complementary, and neither can substitute for the other (Table~\ref{tab:ablation}~(a)). Without LTM, the model still sees the preceding chunk through STM, yet Background and Subject Recall collapse from 4.07 and 4.33 to 2.07 and 3.51, close to the memory-free MiniMax-H3 (2.35 and 3.55) in Table~\ref{tab:main_results}, and Voice Consistency drops from 0.448 to 0.393: local continuity cannot carry identity across a character's or location's absence. {Its seams are the smoothest of all variants (7.05\,dB and 0.017\,s), as it only continues the preceding chunk, but this comes at the cost of recall.} Without STM, the retrieved LTM keeps recall largely intact (3.85 and 4.09), but Audio Continuity falls from 0.486 to 0.427 and Cut F1 from 0.893 to 0.792{, and at chunk seams the Loudness Jump and Silence Gap grow from 7.55\,dB and 0.031\,s to 9.68\,dB and 0.059\,s}: sparse keyframes specify what should reappear, not how to continue from the current moment. LTM thus answers what to remember, and STM how to continue. {Training each variant without the memory, instead of removing it at inference, gives the same picture (rows marked $\dagger$): without LTM, Background / Subject Recall is 2.49 / 3.51, and without STM, Audio Continuity is 0.432. Only the drop in Cut F1 without STM comes from the train--inference mismatch (0.893 when trained without STM). Fine-tuning \hthree{} on \dataset{} without memory leaves recall at 2.14 / 3.68, so the gains come from memory rather than from the training data.}

\paragraph{Goal-Driven Memory Agent.}
\label{sec:abl_selection}
GDMA decides which chunks enter LTM and which frame represents each of their shots, and Table~\ref{tab:ablation}~(b) varies one decision at a time. \textbf{Chunk selection.} A sliding window over the $K$ most recent chunks (Recent + Midpoint) yields the lowest recall (2.54 and 3.70), below even random sampling from the full history (3.25 and 4.07), since returning characters and locations have often left the window. Selecting chunks by prompt relevance (GDMA + Midpoint) raises Background Recall to 3.77. \textbf{Keyframe selection.} Letting GDMA also pick each shot's keyframe further improves Background Recall and Subject Recall to 4.07 and 4.33, respectively, whereas the highest-HPSv3 frame (Random + HPSv3) {raises} Subject Recall (4.21) but not Background Recall (3.19), as the best-looking frame need not show the required view. {Most of the gain in Background Recall over Recent + Midpoint comes from chunk selection (Table~\ref{tab:ablation}(b)). \textbf{Longer histories.} This gain grows with the length of the history. On 20--30-chunk chains, a returning character or location usually appears in only one or two earlier chunks. Random chunks then retrieve only 17\% of returning locations and raise Background Recall only from 2.39 to 2.60, whereas GDMA retrieves 97\% and reaches 3.91. The JoyAI-Echo1.5 Director, whose bank is indexed by character, retrieves only 26\% and reaches 2.88 (Table~\ref{tab:long_selection}).}

\begin{table}[t]
\centering
\caption{{\textbf{Memory selection on different histories.} Retrieved: revisits whose returning location or character is kept in LTM with a two-chunk budget. $\dagger$: official Director implemented in our model.}}
\label{tab:long_selection}
\setlength{\tabcolsep}{8pt}
\resizebox{\linewidth}{!}{%
\begin{tabular}{l cc cc cc cc}
\toprule
& \multicolumn{4}{c}{\textbf{10 chunks}} & \multicolumn{4}{c}{\textbf{20--30 chunks}} \\
\cmidrule(lr){2-5}\cmidrule(lr){6-9}
& \multicolumn{2}{c}{Recall} & \multicolumn{2}{c}{Retrieved} & \multicolumn{2}{c}{Recall} & \multicolumn{2}{c}{Retrieved} \\
\cmidrule(lr){2-3}\cmidrule(lr){4-5}\cmidrule(lr){6-7}\cmidrule(lr){8-9}
\textbf{Memory selection} & BGR$\uparrow$ & SBR$\uparrow$ & Locations & Characters & BGR$\uparrow$ & SBR$\uparrow$ & Locations & Characters \\
\midrule
w/o LTM & 2.07 & 3.51 & -- & -- & 2.39 & 3.88 & -- & -- \\
Random + Midpoint & 3.25 & 4.07 & 70\% & 83\% & 2.60 & 4.44 & 17\% & 20\% \\
JoyAI-Echo1.5 Director$^\dagger$ & 3.79 & \textbf{4.43} & 77\% & 88\% & 2.88 & 4.68 & 26\% & \textbf{91\%} \\
\rowcolor{gray!15}
GDMA (\method{}) & \textbf{4.07} & 4.33 & \textbf{97\%} & \textbf{96\%} & \textbf{3.91} & \textbf{4.76} & \textbf{97\%} & 90\% \\
\bottomrule
\end{tabular}}
\vspace{-10pt}
\end{table}

\paragraph{Audio-Visual Error Recycling.}
\label{sec:abl_aver}
Recycling closes the gap between the clean history seen in training and the imperfect history generated at inference, and it covers both modalities (Table~\ref{tab:ablation}~(c)). Recycling video errors alone, as in SVI, raises Subject Recall from 4.09 to 4.27 and S-MLLM from 3.693 to 3.763, but leaves Background Recall unchanged (3.87 to 3.84). Additionally recycling audio errors brings the largest gains, lifting S-MLLM to 3.948 and Background Recall to 4.07, even though the added perturbation is acoustic. Compared with video-only recycling, AVER reduces Loudness Jump from 8.41 to 7.55\,dB and Silence Gap from 0.042 to 0.031\,s, with a slight improvement in Audio Continuity and small decreases in Voice Consistency and LSE-C. In the listening test (Figure~\ref{fig:appendix_listening}), participants prefer AVER for smoother transitions (37.5\% vs.\ 19.4\%) while rating voice consistency similarly.

\section{Discussion and Conclusion}
We presented \method{}, a long-horizon multi-shot audio-visual generation framework built on complementary memories: LTM recalls characters, voices, and scenes from selected historical chunks, while STM continues ongoing motion and speech. GDMA selects target-relevant chunks and keyframes for LTM at inference, and AVER makes the generator robust to its own imperfect history. We also construct \dataset{}, whose global-to-local annotations make cross-chunk dependencies explicit. On \bench{}, \method{} achieves the strongest subject recall, background recall, and audio continuity without sacrificing script adherence.

\paragraph{Limitations and future work.}
Like other agent-based systems, GDMA relies on an external MLLM, so its selection quality and cost follow the capability of the underlying model; lighter or jointly trained selectors are a natural extension. Our memory is organized at the granularity of chunks and shots, and finer-grained audio-visual memory, for instance at the level of individual speakers or objects, may further benefit dense multi-character scenes. Extending \method{} to hour-scale narratives and interactive generation is another promising direction.

\clearpage
\bibliography{references}
\bibliographystyle{references}

\clearpage
\appendix
\noindent\textbf{Project page:} \url{https://cinelong.github.io/project}

\section{Dataset Construction and Annotation Details}
\label{app:data_details}

\subsection{Dataset Organization and Scale}

\paragraph{Corpus scale and video duration.}
\dataset{} comprises 708,794 cinematic videos, with individual durations ranging from approximately 17 to 148 seconds and a total duration of approximately 20k hours of high-definition audio-visual footage.
The complete video provides the temporal scope for entity registration and cross-chunk annotation; its constituent chunks provide local descriptions within that scope.

\paragraph{Data sourcing and preliminary filtering.}
We assemble the raw corpus from public datasets, including Condensed Movies \citep{bain2020condensed}, Short-Films~20K \citep{ghermi2026longstoryshort}, and OpenHumanVid \citep{li2025openhumanvid}, as well as publicly available videos from online platforms such as YouTube.
We retain source provenance and basic technical metadata throughout processing.
Before annotation, a preliminary filter keeps only videos that decode end-to-end, satisfy the target duration and spatial-resolution ranges, and contain a usable audio track.
We further exclude samples dominated by severe black borders, persistent subtitles or overlaid text, title cards, openings or end credits, black or near-static content, and gross visual or acoustic corruption.
Before VLM inference and chunk-level annotation, we additionally reject near-static candidates using RAFT optical flow \citep{teed2020raft} and apply perceptual quality thresholds using the improved aesthetic predictor \citep{schuhmann2022aesthetic} for visual aesthetics and Audiobox-Aesthetics \citep{tjandra2025audioboxaesthetics} for audio.
We also remove clips whose audio and video are poorly synchronized, as rated from 1 to 5 by an audio-visual quality model (Qwen2.5-Omni-3B \citep{xu2025qwen25omni}) that watches each clip with its audio, keeping clips scored 2 or higher.

\paragraph{Chunk-level annotation within long videos.}
We formulate the dataset as sequential \textit{chunk chains} aligned with the native temporal input budget of the target generator.
We first detect shot boundaries on the source timeline with TransNetV2 \citep{soucek2020transnetv2}, then randomly partition the video into consecutive, non-overlapping temporal intervals that preserve temporal order and cover the video without gaps.
Each chunk is a temporally contextualized generation unit that may contain multiple camera shots. We record the shots overlapping each chunk and their temporal extents within that chunk.
A chunk boundary may occur inside a continuous shot, action, or utterance; these cases are retained as supervision. A \texttt{chunk\_continuity} field records whether each chunk opens on a cut or carries over the last shot of the preceding chunk, and utterances cut by a boundary receive continuation cues in Stage 5.
Within each video sequence, chunks span 8.0 to 25.0 seconds and average 16.8 seconds and $4.6$ detected camera shots. These statistics describe the local annotation units, not the duration or shot count of the complete video. The ordered chunk annotations retain their links to the full sequence through shared entity references, the chunk-continuity field, and dialogue continuation cues.

\subsection{Structured Multimodal Annotations}
\label{app:annotation_fields}

The structured annotation in Figure~\ref{fig:dataset_structure} combines local audio-visual descriptions with persistent entity references.
Each chunk record contains the fields shown in Figure~\ref{fig:dataset_structure}: the chunk index and number of shots, subject definitions, the scene setting, a shot-by-shot integrated multimodal description, the overall soundscape, and non-diegetic music.
Each record also contains a chunk-continuity field.
Subject definitions, the scene setting, and the visual content of the shot descriptions come from Stage 3.
Dialogue, the soundscape, and music come from Stage 5, and chunk continuity is derived from the detected shot boundaries.

\subsection{Five-Stage Automatic Annotation Pipeline}

Reliable chunk-level annotation requires global entity coverage, local visual grounding, sequence-level revision, and audio-visual binding.
We decompose automatic annotation into five constrained stages with structured inputs and outputs.
Qwen3.6-27B \citep{qwen2026qwen36} handles the four visual stages: entity registration, chunk-level presence detection, chunk captioning, and sequence-level revision.
The final audio stage uses WhisperX \citep{bain2023whisperx} to locate speech and Qwen3-Omni-30B-A3B \citep{xu2025qwen3omni} to describe voices and non-speech audio and to bind each line of dialogue to a registered character.

\paragraph{Stage 1: Sparse global entity registration.}
Processing every frame of a long video with a VLM incurs prohibitive visual-token cost.
We instead sample frames uniformly at about 1\,fps over the complete sequence,
\begin{equation}
\mathcal{K}^{\mathrm{reg}}=\{I_{\tau_1},\ldots,I_{\tau_M}\},\qquad M\ll T,
\end{equation}
where $T$ is the total number of source frames, and provide them to Qwen3.6-27B in chronological order in a single call.
The VLM outputs a text-only registry $\mathcal{R}=\{\mathcal{R}_{\mathrm{person}},\mathcal{R}_{\mathrm{object}},\mathcal{R}_{\mathrm{scene}}\}$, in which each entry has an entity type and appearance attributes (e.g., hair color, age group, build, face, and clothing at first appearance for people).
Canonical IDs are assigned programmatically rather than by the VLM.
If an entity is registered twice, for example after a change of clothing, the duplicate entries are merged in Stage 4.
This stage creates registry records and does not generate frame-level or chunk-level captions.
{Unlike MovieBench \citep{wu2025moviebench}, which identifies characters and their voices through a bank built from IMDb cast lists, stills, and reference audio, this stage registers people, key objects, and scenes from the video itself, so the pipeline needs no external cast list and applies beyond films.}

\paragraph{Stage 2: Entity presence detection.}
For each chunk $Y_t$, a VLM matches visible content against the global registry and produces an entity-presence table
\begin{equation}
\mathcal{P}_t=\{\mathcal{P}^{\mathrm{person}}_t,\mathcal{P}^{\mathrm{object}}_t,\mathcal{P}^{\mathrm{scene}}_t\}.
\end{equation}
The table contains only registered entities supported by the chunk, together with their current state, active scene, and observable relations.
Persistent IDs connect reappearing entities across distant chunks.

\paragraph{Stage 3: Grounded chunk captioning.}
Qwen3.6-27B receives the video frames of the current chunk, its presence table, and the global registry, and writes the visual fields in Appendix~\ref{app:annotation_fields}: subject definitions, the scene setting, and the shot-by-shot description.
Subject definitions describe the target state visible in the current chunk.
The shot-by-shot description opens with the visual style of the video and, for each shot, describes framing, visible actions and expressions, and camera motion.
Each shot is marked by \texttt{[Shot $k$]} with its cut time from the TransNetV2 boundaries, and entities are referred to only through registry tags such as \texttt{\textless{}Subject $N$\textgreater{}}; entities not visible in the chunk are not mentioned.
Frames are sampled at 1\,fps, so the number of input frames scales with chunk duration, and captions are limited to 450 words.
Dialogue and non-speech audio are added in Stage 5.

\paragraph{Stage 4: Cross-chunk consistency revision.}
A sequence-level pass of Qwen3.6-27B reviews the ordered chunk captions together with the registry and presence tables.
It corrects mislabeled identity tags and scene inconsistencies, and distinguishes evidence-supported state transitions (e.g., a change of clothing) from annotation drift.
When two registry IDs refer to the same person, the pass merges them into a single ID and replaces the affected captions accordingly.
For each chunk, it either keeps the caption or replaces it with a corrected version.

\paragraph{Stage 5: Speaker-grounded audio.}
WhisperX \citep{bain2023whisperx} locates speech through voice-activity detection and forced alignment and returns sentence-level transcripts with timestamps.
Qwen3-Omni-30B-A3B \citep{xu2025qwen3omni} describes the voice of each speaker and, for each chunk, the ambience and sound effects (the overall soundscape) and the non-diegetic music.
A separate cross-modal binding call to the same model receives the chunk video and audio, the global registry, the shot-level captions from Stage 3, the voice descriptions, and the transcribed sentences, and assigns each sentence to a registered character.
Sentences whose voice matches no registered character are labeled unknown.
Each sentence is inserted into the shot it occupies as speaker-tagged dialogue, e.g., \texttt{\textless{}Subject 2\textgreater{} (S2) says, \textless{}d\textgreater{}[English] \ldots\textless{}/d\textgreater{}}.
A sentence cut by a shot or chunk boundary is split at the boundary, with the first part ending in an ellipsis and the second introduced as a continuation, so that no text is duplicated.

\subsection{{Annotation Audit}}
\label{app:annotation_audit}

{To measure annotation accuracy and the contribution of each stage, we randomly sampled 100 videos (6--10 chunks each) and compared three annotation variants on the same chunks: \emph{single pass}, where a single audio-visual model call sees the whole video with its audio and writes the captions and speaker-tagged dialogue of all chunks at once; \emph{global registration + local grounding}, i.e., Stages 1--3 before revision; and \emph{+ cross-chunk revision}, which adds the revision of Stage 4. The speaker binding of Stage 5 is then applied to the two staged variants. Three human annotators watched only the videos and labeled the people, objects, and scenes present in each chunk as ground truth. They also labeled the speaker of each dialogue line transcribed by Whisper. Gemini 3.1 Pro matched the entities in each annotation to this ground truth. On 20 randomly chosen videos, two annotators checked Gemini's matches and found 95\% of them correct. All metrics were computed by script (Table~\ref{tab:annotation_audit}).}

\begin{table}[h]
\centering
\caption{{\textbf{Annotation audit on 100 randomly sampled videos.} Entity precision: share of mentioned entities that appear in the chunk. Entity recall: share of ground-truth entities that are mentioned. ID accuracy: share of ground-truth entity appearances mentioned with the entity's own consistent ID across chunks. Speaker binding: share of dialogue lines bound to the correct registered character.}}
\label{tab:annotation_audit}
\resizebox{\linewidth}{!}{%
\begin{tabular}{l cccc}
\toprule
\textbf{Annotation} & Entity precision$\uparrow$ & Entity recall$\uparrow$ & ID accuracy$\uparrow$ & Speaker binding$\uparrow$ \\
\midrule
Single pass (whole video at once) & 75.2\% & 78.9\% & 64.7\% & 62.6\% \\
Global registration + local grounding & 92.5\% & 93.2\% & 81.7\% & 78.2\% \\
\rowcolor{gray!15}
+ Cross-chunk revision & \textbf{95.1\%} & \textbf{95.3\%} & \textbf{92.1\%} & \textbf{91.4\%} \\
\bottomrule
\end{tabular}}
\end{table}

{Global registration and local grounding make the annotations both more precise and more complete than single-pass annotation, raising entity precision / recall from 75.2\% / 78.9\% to 92.5\% / 93.2\%. Cross-chunk revision mainly improves ID accuracy (81.7\% to 92.1\%) and speaker binding (78.2\% to 91.4\%). It adds no new entities to the registry. Instead, it binds mentions that a chunk left without an ID (e.g., ``a man'' or ``he'') or with a wrong ID, such as the same person after a change of clothing, to their registered IDs, which also slightly raises precision and recall. Entities missed in Stage 1 are not added later, since chunk-level additions could register the same person twice. Stage 1 keeps such misses rare by scanning the whole timeline.}

\section{Memory and Agent Implementation}
\label{app:memory_implementation}

\paragraph{Memory budget.}
During training, we sample up to four historical chunks uniformly without replacement for LTM.
At inference, we use up to two historical chunks ($K=2$). If the history fits within the corresponding budget, we retain all available chunks.
STM is attached separately and does not consume an LTM slot.
Both memories are empty at the first step unless an initial reference is supplied.
This is a fixed implementation setting, not a requirement of the memory formulation.

\paragraph{Backbone and fine-tuning.}
All experiments build on the pretrained \hthree{} (33B) joint audio-visual backbone \citep{minimax2026h3}, which we fine-tune with LoRA \citep{hu2022lora}{ on \dataset{}. The LoRA has rank 128 and is applied to the attention and MLP projections, giving 0.6B trainable parameters, while the backbone stays frozen. We train with AdamW at a learning rate of $10^{-5}$ on 32 GPUs. All separately trained variants in Tables~\ref{tab:ablation} and~\ref{tab:full_ablation} share this configuration and training schedule.}

\paragraph{Backbone tokenization.}
The causal visual VAE maps video to normalized latents $z_t^v\in\mathbb R^{24\times F\times H/16\times W/16}$.
A $1\times2\times2$ patchification produces tokens $x_t^v\in\mathbb R^{L_v\times96}$ with $L_v=F(H/32)(W/32)$; the audio encoder produces aligned tokens $x_t^a\in\mathbb R^{L_a\times d_a}$.
Both modalities condition the joint flow-matching backbone.

\paragraph{STM alignment.}
The backbone temporal grid restricts visual STM to $L_{\mathrm{STM}}^v=5k+2$ latent frames, corresponding to $17k+5$ pixel frames.
The fixed setting $k=1$ gives seven latent frames, 22 pixel frames ($22/24\approx0.92$ seconds), and 37 aligned audio latent frames.
This is a packing constraint of the backbone.
Both LTM and STM retain original temporal positions through multimodal rotary embeddings.
When the predecessor is also selected for LTM, its audio is split into an LTM prefix and the STM suffix, so each audio token appears once at its original position; this also prevents clean LTM audio from duplicating an STM suffix perturbed by AVER.

\paragraph{Replay buffers and strength.}
{
\begin{itemize}
\setlength{\itemsep}{1pt}\setlength{\parskip}{0pt}
\item \textbf{Construction.} Residuals need no extra forward pass: the clean latent implied by the model's one-step prediction differs from the ground truth by $e_q=\sigma(v_q-\hat v_q)$, which we detach and store.
\item \textbf{Storage.} Residuals are indexed by modality, latent shape, and noise level, keeping the most recent one per entry.
\item \textbf{Scaling.} They are added at their original amplitude, without rescaling.
\item \textbf{Sampling.} 20\% of the training steps stay clean; in the others, a stored residual is drawn uniformly and added to the STM of each modality with $p_q=0.9$ in Eq.~\eqref{eq:av_replay}. Following SVI, a residual from the same noise level is also added to the input of the target chunk, while the regression target stays clean.
\end{itemize}
Video-only recycling disables the audio residuals, and No Recycling disables all of them.}

\paragraph{Candidate reduction.}
Frames are sampled at stride two (12 fps at 24 fps output).
Within each shot, CLIP-L embeddings retain a frame only when its cosine distance to the nearest retained embedding exceeds $\tau$.
The threshold increases from 0.10 to 0.60 in steps of 0.05 when the shot budget is exceeded.
HPSv3 then retains candidates within 1.5 of the shot's maximum and protects its highest-scoring frame.
Chunk-level pruning removes lower-scoring candidates only from shots with multiple representatives.
The configured budget is $\min(12,S_j+\lfloor T_j/4\rfloor)$ for duration $T_j$ in seconds.

\paragraph{Agent execution.}
GDMA supports Gemini 3.1 Pro or a locally deployed Qwen3.6-27B model \citep{qwen2026qwen36}. {All reported results use Gemini 3.1 Pro as the selector.}
The response includes a usefulness flag, a relevance score in $[0,1]$, and per-shot frame choices.
Chunks are ranked by relevance to fill $\min(K,t)$ slots, and chunk indices and frame choices are validated before the selected observations are encoded.
Communication failure after two retries or an incomplete required frame assignment stops generation, rather than silently replacing GDMA with another policy.

\subsection{{Cost and Scaling of Goal-Driven Retrieval}}
\label{app:retrieval_cost}

{We measured the cost of GDMA on chains of 10, 20, and 30 chunks (144--431\,s of video), each generated on a single GPU with Gemini 3.1 Pro as the selector.}

\paragraph{{Retrieval latency.}}
{To retrieve memory for chunk $t$, the selector scores each of the $t$ past chunks with one MLLM call. A call takes 18\,s on average over 9,235 calls and does not slow down as the history grows, while its prompt grows from 8k tokens at chunk 1 to 22k at chunk 29. What grows with the history is the number of calls, which are independent and run concurrently (Table~\ref{tab:retrieval_latency}). Even for the last chunk of a 7-minute video, retrieval takes 67\,s with 8 concurrent calls, against about 260\,s to generate the chunk.}

\begin{table}[h]
\centering
\caption{{\textbf{Retrieval latency of GDMA when generating chunk $t$.} The selector makes one MLLM call per past chunk. Retrieval time is the wall-clock time to complete all calls of the chunk, either sending all calls at the same time, so that the time is that of the slowest call, or running at most 8 calls in parallel. Generation time is the time to generate chunk $t$ itself.}}
\label{tab:retrieval_latency}
\small
\begin{tabular}{c c cc c}
\toprule
& & \multicolumn{2}{c}{\textbf{Retrieval time}} & \\
\cmidrule(lr){3-4}
\textbf{Chunk $t$} & \textbf{MLLM calls} & All calls in parallel & At most 8 in parallel & \textbf{Generation time} \\
\midrule
1 & 1 & 18\,s & 18\,s & 242\,s \\
10 & 10 & 26\,s & 32\,s & 262\,s \\
20 & 20 & 28\,s & 58\,s & 260\,s \\
29 & 29 & 27\,s & 67\,s & 258\,s \\
\bottomrule
\end{tabular}
\end{table}

\paragraph{{Generation cost.}}
{Because the generator always receives $K=2$ retrieved chunks, the cost per chunk stays constant from the third to the thirtieth chunk (Table~\ref{tab:generation_cost}). The extra time over the base model comes from the memory tokens, which lengthen the input sequence of the generator. The history kept for retrieval (prompts, candidate keyframes, and audio latents) takes 3.9, 7.9, and 12.1\,MiB for 10, 20, and 30 chunks, against 101, 215, and 326\,MiB of generated video.}

\begin{table}[h]
\centering
\caption{{\textbf{Generation cost per chunk and total generation time.} Base Model: \hthree{}. Fixed memory: the same generator with a fixed memory policy and no MLLM call.}}
\label{tab:generation_cost}
\resizebox{\linewidth}{!}{%
\begin{tabular}{l ccc ccc}
\toprule
& \multicolumn{3}{c}{\textbf{Per chunk}} & \multicolumn{3}{c}{\textbf{Total time}} \\
\cmidrule(lr){2-4}\cmidrule(lr){5-7}
\textbf{Method} & Input tokens & Time & GPU memory & 10 chunks & 20 chunks & 30 chunks \\
\midrule
Base Model & 42k & 194\,s & 74\,GiB & 29\,min & 1.03\,h & 1.58\,h \\
Fixed memory & 48--49k & 258\,s & 79\,GiB & 39\,min & 1.38\,h & 2.07\,h \\
Ours & 48--50k & 260\,s & 79\,GiB & 44\,min & 1.61\,h & 2.65\,h \\
\bottomrule
\end{tabular}}
\end{table}

\paragraph{{Matched conditioning budget.}}
{LTM is capped at two chunks, so the conditioning budget has a fixed upper bound and does not grow with the history. Every memory policy of Table~\ref{tab:ablation}~(b) fills the same memory, i.e., two chunks, one keyframe per shot, and the full chunk audio. The tokens they actually give to the generator differ by at most 2\% (Table~\ref{tab:cond_tokens}), so the gains of GDMA come from which chunks and keyframes it selects, not from a larger conditioning budget.}

\begin{table}[h]
\centering
\caption{{\textbf{Conditioning tokens per target chunk} for the memory policies of Table~\ref{tab:ablation}~(b).}}
\label{tab:cond_tokens}
\small
\begin{tabular}{l cc}
\toprule
\textbf{Memory policy} & Image tokens & Audio tokens \\
\midrule
Recent + Midpoint & 2,548 & 1,113 \\
Random + Midpoint & 2,537 & 1,140 \\
Random + HPSv3 & 2,534 & 1,140 \\
GDMA + Midpoint & 2,554 & 1,137 \\
\rowcolor{gray!15}
GDMA (\method{}) & 2,531 & 1,137 \\
\bottomrule
\end{tabular}
\end{table}

\paragraph{{What the retrieval buys.}}
{On the supplementary benchmark (Appendix~\ref{app:supp_bench}), for revisits after absences longer than the longest training video, Subject Recall / Background Recall is 4.76 / 4.03 for \method{} against 4.16 / 2.17 for the fixed memory policy. Goal-driven retrieval thus recovers characters and locations that fixed policies lose, for about 28\% extra time on a 7-minute video. Because each past chunk is scored by an independent call and the generator always receives a fixed two-chunk memory, retrieval stays well below the generation time of a chunk even at the end of a 7-minute video (67\,s against about 260\,s), and the per-chunk generation cost does not grow with the history. When all calls are sent in parallel, retrieval takes at most 28\,s at any history length (Table~\ref{tab:retrieval_latency}). Since this time is set by a single MLLM call, it will shrink further as faster multimodal models become available.}

\subsection{{TA-RoPE Beyond the Training Horizon}}
\label{app:tarope_horizon}

\paragraph{{Memory-to-target offsets.}}
{TA-RoPE keeps the original timestamps of memory tokens, so the offset between a memory keyframe and the first frame of the target chunk grows with the chain length. In training, these offsets have a median of 24.0\,s and never exceed 130\,s. At inference on the 20- and 30-chunk chains of the supplementary benchmark (Appendix~\ref{app:supp_bench}), about a quarter to a third of them exceed 140\,s (Table~\ref{tab:offsets}).}

\begin{table}[h]
\centering
\caption{{\textbf{Memory-to-target offsets} between each LTM keyframe and the first frame of the target chunk.}}
\label{tab:offsets}
\small
\begin{tabular}{l ccc}
\toprule
\textbf{Setting} & Median & Max & Offsets $>140$\,s \\
\midrule
Training & 24.0\,s & 129.6\,s & 0\% \\
Inference, 10 chunks (144\,s, \bench{}) & 24.9\,s & 129.4\,s & 0\% \\
Inference, 20 chunks (288\,s) & 65.7\,s & 273.1\,s & 24.3\% \\
Inference, 30 chunks (431\,s) & 82.0\,s & 416.9\,s & 31.6\% \\
\bottomrule
\end{tabular}
\end{table}

\paragraph{{Bounded and remapped temporal indices.}}
{For 40 revisits of the supplementary benchmark
whose source lies 158--359\,s before the target, we regenerated the target chunk with the same retrieved memories and noise, and changed only the temporal indices of the memory tokens. \emph{Bounded} indices clamp every offset beyond 130\,s to 130\,s. \emph{Remapped} indices compress the gaps between the memory chunks proportionally so that all memory lies within 130\,s. Table~\ref{tab:tarope_recall} reports identity (Subject Recall) and scene (Background Recall) scores by gap, and Table~\ref{tab:tarope_metrics} the other metrics on the regenerated chunks.}

\begin{table}[h]
\centering
\caption{{\textbf{Subject Recall (SBR) and Background Recall (BGR) by memory-to-target gap} beyond the training horizon, for three temporal indexings of the same retrieved memories. No difference between the schemes is significant (paired sign-flip tests over scripts, Holm-corrected).}}
\label{tab:tarope_recall}
\resizebox{\linewidth}{!}{%
\begin{tabular}{l cc cc}
\toprule
& \multicolumn{2}{c}{\textbf{SBR}} & \multicolumn{2}{c}{\textbf{BGR}} \\
\cmidrule(lr){2-3}\cmidrule(lr){4-5}
\textbf{Temporal indices} & 158--244\,s & 288--359\,s & 158--201\,s & 288--302\,s \\
\midrule
Original timestamps (TA-RoPE) & 4.95 & 5.00 & 4.30 & 3.67 \\
Bounded (clamped at 130\,s) & 4.91 & 5.00 & 4.00 & 3.00 \\
Remapped (compressed into 130\,s) & 4.95 & 4.70 & 4.50 & 4.00 \\
\bottomrule
\end{tabular}}
\end{table}

\begin{table}[h]
\centering
\caption{{\textbf{Other metrics on the regenerated target chunks} beyond the training horizon. No difference between the schemes is significant (paired sign-flip tests over scripts, Holm-corrected).}}
\label{tab:tarope_metrics}
\resizebox{\linewidth}{!}{%
\begin{tabular}{l cccc cccc ccc}
\toprule
\textbf{Temporal indices} & VC$\uparrow$ & AC$\uparrow$ & LJ$\downarrow$ & S-MLLM$\uparrow$ & Cut F1$\uparrow$ & SPR$\uparrow$ & CLIP$\uparrow$ & IQ$\uparrow$ & SBC$\uparrow$ & BGC$\uparrow$ & LSE-C$\uparrow$ \\
\midrule
Original timestamps (TA-RoPE) & 0.420 & 0.358 & 10.35 & 4.393 & 0.952 & 0.992 & 0.270 & 0.739 & 0.950 & 0.944 & 4.49 \\
Bounded & 0.389 & 0.355 & 9.43 & 4.262 & 0.987 & 0.991 & 0.272 & 0.742 & 0.949 & 0.945 & 4.41 \\
Remapped & 0.377 & 0.357 & 10.41 & 4.262 & 0.964 & 0.991 & 0.266 & 0.739 & 0.950 & 0.947 & 4.68 \\
\bottomrule
\end{tabular}}
\end{table}

{Beyond the training horizon, SBR and BGR with original timestamps stay high, and the three schemes give comparable recall, with no consistent advantage for bounded or remapped indices. Script adherence and audio-visual quality do not differ significantly between the three schemes either (Table~\ref{tab:tarope_metrics}).
 TA-RoPE thus remains robust for character revisits up to 359\,s and location revisits up to 302\,s, about 2.4 and 2.0 times the longest training video.}

\section{Full Ablation Results}
\label{app:full_ablation}

Table~\ref{tab:full_ablation} reports all {fourteen} metrics of Table~\ref{tab:main_results} for every row of Table~\ref{tab:ablation}, whose setting columns define each row.

\begin{table}[h]
\centering
\caption{\textbf{Full ablation results on \bench{}.} Rows and blocks follow Table~\ref{tab:ablation}; metric groups follow Table~\ref{tab:main_results}. The shaded row is the full model. $\dagger$: trained separately with the same data, LoRA configuration, and training schedule as \method{}.}
\label{tab:full_ablation}
\setlength{\tabcolsep}{3pt}
\resizebox{\linewidth}{!}{%
\begin{tabular}{l cccccc cccc cccc}
\toprule
 & \multicolumn{6}{c}{\textbf{Cross-shot Consistency}}
 & \multicolumn{4}{c}{\textbf{Script Adherence}}
 & \multicolumn{4}{c}{\textbf{Intra-shot Quality}} \\
\cmidrule(lr){2-7}\cmidrule(lr){8-11}\cmidrule(lr){12-15}
\textbf{Setting}
 & \shortstack{BGR$\uparrow$} & \shortstack{SBR$\uparrow$} & \shortstack{VC$\uparrow$} & \shortstack{AC$\uparrow$} & \shortstack{LJ$\downarrow$} & \shortstack{SG$\downarrow$}
 & \shortstack{S-MLLM$\uparrow$} & \shortstack{Cut F1$\uparrow$} & \shortstack{SPR$\uparrow$} & \shortstack{CLIP$\uparrow$}
 & \shortstack{IQ$\uparrow$} & \shortstack{SBC$\uparrow$} & \shortstack{BGC$\uparrow$} & \shortstack{LSE-C$\uparrow$} \\
\midrule
\rowcolor{gray!15}
Full (\method{}) & 4.07 & 4.33 & 0.448 & 0.486 & 7.55 & 0.031 & 3.948 & 0.893 & 0.993 & 0.277 & 0.702 & 0.940 & 0.949 & 2.66 \\
\midrule
\multicolumn{15}{l}{\textit{(a) Memory at inference and in training}} \\
No memory, trained$^\dagger$ & 2.14 & 3.68 & 0.376 & 0.332 & 10.92 & 0.067 & 3.920 & 0.826 & 0.992 & 0.277 & 0.714 & 0.926 & 0.942 & 2.61 \\
w/o STM & 3.85 & 4.09 & 0.437 & 0.427 & 9.68 & 0.059 & 3.900 & 0.792 & 0.992 & 0.277 & 0.705 & 0.943 & 0.950 & 2.67 \\
w/o STM, trained$^\dagger$ & 3.99 & 4.11 & 0.443 & 0.432 & 9.69 & 0.050 & 4.059 & 0.893 & 0.992 & 0.278 & 0.702 & 0.943 & 0.952 & 2.77 \\
w/o LTM & 2.07 & 3.51 & 0.393 & 0.449 & 7.05 & 0.017 & 3.967 & 0.881 & 0.980 & 0.277 & 0.711 & 0.940 & 0.947 & 2.59 \\
w/o LTM, trained$^\dagger$ & 2.49 & 3.51 & 0.392 & 0.455 & 7.50 & 0.022 & 4.023 & 0.956 & 0.993 & 0.277 & 0.711 & 0.942 & 0.951 & 2.71 \\
\midrule
\multicolumn{15}{l}{\textit{(b) LTM selection policy}} \\
Recent + Midpoint & 2.54 & 3.70 & 0.441 & 0.476 & 7.52 & 0.038 & 3.937 & 0.879 & 0.989 & 0.278 & 0.701 & 0.941 & 0.949 & 2.73 \\
Random + Midpoint & 3.25 & 4.07 & 0.443 & 0.463 & 7.80 & 0.033 & 3.856 & 0.891 & 0.992 & 0.277 & 0.699 & 0.941 & 0.950 & 2.73 \\
Random + HPSv3 & 3.19 & 4.21 & 0.460 & 0.482 & 7.68 & 0.035 & 3.826 & 0.880 & 0.995 & 0.277 & 0.702 & 0.940 & 0.949 & 2.72 \\
GDMA + Midpoint & 3.77 & 4.16 & 0.458 & 0.464 & 7.52 & 0.034 & 3.826 & 0.876 & 0.991 & 0.277 & 0.701 & 0.941 & 0.949 & 2.62 \\
\midrule
\multicolumn{15}{l}{\textit{(c) Error recycling during training}} \\
No Recycling & 3.87 & 4.09 & 0.455 & 0.470 & 8.92 & 0.039 & 3.693 & 0.910 & 0.994 & 0.276 & 0.706 & 0.941 & 0.949 & 2.67 \\
Video-only (VER) & 3.84 & 4.27 & 0.467 & 0.480 & 8.41 & 0.042 & 3.763 & 0.920 & 0.994 & 0.276 & 0.703 & 0.940 & 0.949 & 2.72 \\
\bottomrule
\end{tabular}}
\end{table}

\providecommand{\cellci}[2]{\begin{tabular}{@{}c@{}}#1\\[-2pt]{\scriptsize #2}\end{tabular}}

\subsection{{Recycled Errors versus Generic Audio Noise}}
\label{app:noise_control}

{To test whether AVER helps only by perturbing the audio memory, we trained a control with the same data, LoRA configuration, and training schedule, in which video errors are recycled as in VER and the recycled audio residuals are replaced by Gaussian noise of matched strength (Table~\ref{tab:noise_control}). The control also improves S-MLLM over VER (3.843 vs.\ 3.763), and its Voice Consistency (0.452) shows the same slight decrease as AVER, so this decrease is an effect of perturbing the audio memory in general rather than of recycling in particular. In the boundary-focused listening test (Figure~\ref{fig:appendix_listening}), listeners prefer AVER over VER for the transition at chunk seams (37.5\% vs.\ 19.4\%) and even slightly more often in voice consistency (23.1\% vs.\ 20.0\%, with 56.9\% judged similar). Compared with strength-matched Gaussian noise, AVER achieves higher Audio Continuity (0.486 vs.\ 0.468) and S-MLLM (3.948 vs.\ 3.843), while also yielding slightly higher Background and Subject Recall. Training on an imperfect audio history thus helps, and the model's own errors provide the most effective one, without extra computation or a noise strength to choose.}

\begin{table}[h]
\centering
\caption{{\textbf{Recycled audio errors versus strength-matched Gaussian audio noise.} $\dagger$: trained separately with the same data, LoRA configuration, and training schedule as \method{}.}}
\label{tab:noise_control}
\resizebox{\linewidth}{!}{%
\begin{tabular}{l ccccccc}
\toprule
\textbf{Recycling} & BGR$\uparrow$ & SBR$\uparrow$ & VC$\uparrow$ & AC$\uparrow$ & S-MLLM$\uparrow$ & Cut F1$\uparrow$ & LSE-C$\uparrow$ \\
\midrule
No Recycling & 3.87 & 4.09 & 0.455 & 0.470 & 3.693 & 0.910 & 2.67 \\
Video-only (VER) & 3.84 & 4.27 & 0.467 & 0.480 & 3.763 & 0.920 & 2.72 \\
VER + Gaussian audio noise$^\dagger$ & 3.99 & 4.28 & 0.452 & 0.468 & 3.843 & 0.899 & 2.68 \\
\rowcolor{gray!15}
AVER (\method{}) & 4.07 & 4.33 & 0.448 & 0.486 & 3.948 & 0.893 & 2.66 \\
\bottomrule
\end{tabular}}
\end{table}

\section{Evaluation Details}
\label{app:evaluation}
This appendix complements Section~\ref{sec:experimental_setup} with the baseline settings, metric implementations, prompt formats, ablation configurations, and supplementary cases. All methods are evaluated on the complete chains of \bench{} (30 scripts $\times$ 10 chunks; Section~\ref{sec:benchmark}). Evaluator models, judge prompts, and thresholds are identical across methods.

\begin{table*}[t]
\centering
\caption{\textbf{Main comparison on \bench{}.} \textbf{Bold}: best. \underline{underline}: second best. $\dagger$: video-only. --: not applicable.}
\label{tab:external-1}
\resizebox{\textwidth}{!}{%
\begin{tabular}{l cccccc cccc cccc}
\toprule
 & \multicolumn{6}{c}{\textbf{Cross-shot Consistency}}
 & \multicolumn{4}{c}{\textbf{Script Adherence}}
 & \multicolumn{4}{c}{\textbf{Intra-shot Quality}} \\
\cmidrule(lr){2-7}\cmidrule(lr){8-11}\cmidrule(lr){12-15}
\textbf{Method}
 & \shortstack{BGR$\uparrow$} & \shortstack{SBR$\uparrow$} & \shortstack{VC$\uparrow$} & \shortstack{AC$\uparrow$} & \shortstack{LJ$\downarrow$} & \shortstack{SG$\downarrow$}
 & \shortstack{S-MLLM$\uparrow$} & \shortstack{Cut F1$\uparrow$} & \shortstack{SPR$\uparrow$} & \shortstack{CLIP$\uparrow$}
 & \shortstack{IQ$\uparrow$} & \shortstack{SBC$\uparrow$} & \shortstack{BGC$\uparrow$} & \shortstack{LSE-C$\uparrow$} \\
\midrule
ShotStream$^\dagger$ \citep{luo2026shotstream}
 & 2.83 & 2.86 & -- & -- & -- & --
 & 1.737 & -- & -- & 0.247
 & \textbf{0.711} & \textbf{0.975} & \textbf{0.968} & -- \\
StoryMem$^\dagger$ \citep{li2025storymem}
 & \underline{3.60} & 2.98 & -- & -- & -- & --
 & 2.578 & -- & -- & 0.268
 & 0.683 & 0.909 & 0.935 & -- \\
\midrule
JavisDiT++ \citep{liu2026javisdit++}
 & 1.89 & 2.56 & 0.344 & 0.282 & 11.52 & \underline{0.053}
 & 1.763 & -- & 0.034 & 0.265
 & 0.666 & 0.814 & 0.885 & 0.74 \\
LTX2.3 \citep{hacohen2026ltx2}
 & 2.01 & 3.12 & 0.328 & \underline{0.393} & 9.59 & 0.104
 & 2.326 & -- & 0.906 & 0.259
 & 0.560 & 0.846 & 0.916 & 2.22 \\
LTX2.5 \citep{hacohen2026ltx2}
 & 1.83 & 2.36 & 0.409 & \underline{0.393} & 9.97 & 0.091
 & 3.163 & 0.108 & 0.974 & 0.260
 & 0.673 & 0.840 & 0.918 & 2.57 \\
JoyAI-Echo1.5 \citep{echovideo15_2026}
 & 2.59 & 2.85 & \textbf{0.473} & 0.272 & \underline{9.57} & 0.071
 & 2.967 & 0.126 & 0.971 & 0.266
 & 0.655 & 0.921 & 0.939 & 2.44 \\
MiniMax-H3 \citep{minimax2026h3}
 & 2.35 & \underline{3.55} & 0.383 & 0.328 & 11.10 & 0.074
 & \underline{3.770} & \textbf{0.915} & \underline{0.985} & \underline{0.271}
 & \underline{0.710} & 0.918 & 0.944 & \underline{2.59} \\
\rowcolor{gray!15}
\method{} (Ours)
 & \textbf{4.07} & \textbf{4.33} & \underline{0.448} & \textbf{0.486} & \textbf{7.55} & \textbf{0.031}
 & \textbf{3.948} & \underline{0.893} & \textbf{0.993} & \textbf{0.277}
 & 0.702 & \underline{0.940} & \underline{0.949} & \textbf{2.66} \\
\bottomrule
\end{tabular}}
\end{table*}

\subsection{Baseline Details}

\paragraph{Shared protocol.}
All methods receive the same \bench{} scripts, converted deterministically into each model's native prompt format: shot-level models receive one prompt per scripted shot, chunk-level models receive the whole chunk with its cut timestamps, and the video-only models receive dialogue as speaking actions without the spoken text. Shot-level models are limited to about 5\,s per call, so shots longer than this limit are clipped and are only let to generated the 5\,s segments; all evaluation aligns outputs to the script through the generation timeline, so this does not affect how shots are matched.

\paragraph{ShotStream~\citep{luo2026shotstream}.}
We use the released checkpoint at its native 480$\times$832 and 16\,fps with 4 distilled sampling steps. Each scripted shot (up to 81 frames) starts a new stream. Following the official implementation, the model is conditioned on 6 context frames sampled uniformly over all previous shots of the story, together with their captions. It does not generate audio.

\paragraph{StoryMem~\citep{li2025storymem}.}
We follow the official pipeline: the first shot is generated by Wan2.2-T2V-A14B, and every later shot by Wan2.2-I2V-A14B with the MI2V LoRA, conditioned on a memory bank of up to 10 keyframes (the first 3 kept fixed). Keyframes are extracted from the model's own outputs with the official CLIP- and HPSv3-based selection. We use 480$\times$832, 16\,fps, up to 81 frames per shot, and 40 sampling steps. It does not generate audio.

\paragraph{JavisDiT++~\citep{liu2026javisdit++}}
JavisDiT++ has no continuation or memory mechanism. We generate every scripted shot independently with the official text-to-audio-video model (480$\times$864, 16\,fps, up to 81 frames, 50 sampling steps) and concatenate the clips along the timeline.

\paragraph{LTX2.3 and LTX2.5.~\citep{hacohen2026ltx2}}
Both use the official two-stage pipeline at 1024$\times$1536 and 24\,fps with 30 sampling steps. They are chained by prefix extension: every call after the first re-encodes the last 57 frames (8 latent frames) of the previous clip and injects them as clean latents at the start of the sequence; the prefix is removed after decoding. The prefix length follows the official extension example; we also condition on the prefix audio so that the soundtrack continues across calls. LTX2.3 is called once per shot (up to 121 new frames). LTX2.5 is called once per chunk (345 new frames) with the whole multi-shot chunk script, including cut timestamps.

\paragraph{JoyAI-Echo1.5.~\citep{echovideo15_2026}}
We use the official model at 736$\times$1280 and 25\,fps with 8 sampling steps, one request per chunk (361 frames). Memory across chunks is built by the official VLM Director: after each chunk, a VLM (Gemini 3.1 Pro) reviews candidate frames and selects a reference frame for each character {when it first appears, which later reviews may replace,} and a representative frame of the previous shot, each paired with the audio of its source chunk. {The next request receives the references of the characters named in its caption together with this frame. Following the official code, we keep the previous-shot frame across scene changes, whereas the paper of JoyAI-Echo1.5 starts each new scene with fresh scene context.}

\paragraph{MiniMax-H3.~\citep{minimax2026h3}}
We use the official FL2VA mode of Minimax-H3 with its default settings (768$\times$1344, 24\,fps, CFG-distilled, 49 sampling steps), one request per chunk (345 frames). Chunk~0 is generated from text only; every later chunk is conditioned on the last decoded frame of the previous chunk as its first frame. No audio or other context crosses chunk boundaries.

\subsection{Metric Implementation}
\label{app:metrics}

Metrics are computed per case and averaged over the cases for which each metric is defined. Audio metrics are not applicable to the video-only baselines, and Cut F1 is not applicable to shot-level generators, whose cuts are placed by the scheduler.

\paragraph{Shot units.}
VC, IQ, SBC, BGC, and LSE-C are computed on shot units. For shot-level generators, each generation call is one unit. For chunk-level generators, hard cuts are detected with the PySceneDetect AdaptiveDetector (threshold 3.0, minimum 12 frames; F1 = 0.94 at 0.5\,s tolerance on videos with known cut times); cuts within 0.5\,s of a chunk boundary are ignored, and each segment is assigned to the scripted shot it overlaps most. Segments shorter than 0.5\,s are dropped, and multi-shot chunks without any detected cut are excluded.

\paragraph{Cross-shot consistency.}
SBR and BGR are scored by Gemini 3.1 Pro (temperature 0, JSON output) on a 1--5 scale. Targets are selected with a fixed seed independently of the method, so every method is scored on the same targets. Inputs are muted and resized to a 480-pixel short side, and prompts never contain method names.
BGR targets are chunks that return to a previously visited location after the preceding chunk was set elsewhere. The VLM receives the returning chunk and the chunk of the last visit, and scores only the location (layout, props, lighting, and palette), ignoring camera changes and changes stated in the script.
SBR targets are pairs of shots showing the same character in two chunks separated by at least one chunk where the character is absent. Each side is represented by the four frames with the largest detected faces. The VLM first localizes the character, scoring 1 if it is not found, and then compares stable identity cues (face, hair, outfit, and body), ignoring expression, viewpoint, and scripted costume changes.

For VC, the dialogue stem is separated with TIGER-DnR and transcribed with Whisper-large-v3. Transcript segments are aligned to the scripted lines by monotonic dynamic programming and inherit the speaker of a line when their character-level similarity is at least 0.3. Aligned segments of at least 0.6\,s are embedded with CAM++; embeddings are averaged per speaker and shot, and VC is the mean cosine similarity over all shot pairs of the same speaker. Cases without aligned speech are excluded.

AC is measured at every chunk seam of the stitched output. We take 2\,s of audio on each side of the seam, embed both windows with LAION-CLAP, and use their cosine similarity; AC averages this over the seams of a case.

\paragraph{Script adherence.}
For the reported S-MLLM scores, we used Gemini 3.1 Pro (temperature 0) to rate every chunk except the first. The judge receives the chunk re-encoded at 6\,fps and 384-pixel width with its audio, together with the chunk script (subjects, shots, dialogue, and sound requirements), and gives a 1--5 score on high-level script semantics: characters, actions, relations, scenes, props, and shot order. It is instructed not to judge identity, voice, exact cut timing, verbatim dialogue, or audio-visual synchrony, which are covered by other metrics. S-MLLM is the mean of these scores within each case.

For Cut F1, scripted within-chunk cut times are matched one-to-one with detected cuts by Hungarian matching; matched pairs within 0.5\,s are true positives. True positives, false positives, and false negatives are summed over the chunks of a case before computing F1.

For SPR, the audio of each chunk with scripted dialogue is transcribed with Whisper-large-v3 and compared with the concatenated scripted lines of that chunk. Chinese, Cantonese, Japanese, and Thai are tokenized by character, and other languages by lowercased words without punctuation. After alignment, reference tokens that are neither deleted nor substituted count as hits, and SPR is the number of hits divided by the number of reference tokens, pooled over the chunks of a case.

CLIP is computed on every scripted shot over its scheduled interval, so it does not depend on cut detection. Eight uniformly sampled frames are encoded with CLIP ViT-L/14 and averaged. The text is the shot description with dialogue and sound descriptions removed and subject tags replaced by nouns; each sentence is truncated to 77 tokens and the sentence embeddings are averaged. The score is the cosine similarity between the two.

\paragraph{Intra-shot quality.}
IQ, SBC, and BGC use the official VBench implementation on shot units. IQ scores frames with MUSIQ after resizing the longer side to 512 pixels, which partly reduces resolution differences across methods. SBC and BGC compare each frame with the previous frame and the first frame using DINO ViT-B/16 and CLIP ViT-B/32 features, respectively.

LSE-C is computed with SyncNet on shot units whose scripted shot contains dialogue. Frames are resampled to 25\,fps, faces are detected with S3FD and tracked, and LSE-C is the median minus the minimum of the average audio-visual distance over offsets of $\pm$15 frames, averaged over all face tracks of a case. Because most shots are shorter than 4\,s, we require tracks of at least 25 frames and faces of at least 64 pixels instead of the official 100 frames and 100 pixels, so absolute values are lower than those reported in prior work.

\subsection{{Boundary-Sensitive Audio Measurements}}
\label{app:boundary_measures}

{CLAP-based Audio Continuity measures whether the acoustic scene continues across a chunk boundary, but not whether the acoustic conditions stay stable or the speech is interrupted. We therefore measure four properties at all 270 chunk boundaries of \bench{} for every method that generates audio. \emph{Loudness jump} is the absolute difference in level between the 0.5\,s before and after the boundary. \emph{Spectral jump} is the mean absolute difference between the log-mel spectra of the same two windows. \emph{Silence gap} is the duration of the contiguous 20\,ms frames next to the boundary whose level lies at least 20\,dB below the median level of the surrounding 4\,s, so that a uniformly quiet scene does not count as a gap. \emph{Cut-off words} is the share of speech-adjacent boundaries (a word ending within 0.5\,s before, starting within 0.5\,s after, or spanning the boundary, from Whisper word timestamps) at which the boundary word is a fragment or has a confidence below the 5th percentile measured at random positions inside speech. All four are lower-is-better, computed per case and averaged over cases. We verified that each measure responds to a defect inserted on purpose (a gain step, inserted silence, or cut, deleted or repeated speech).}

{\method{} has the smallest loudness jump, silence gap and share of cut-off words, and a spectral jump on par with the lowest. Every chunk boundary is also a scripted cut, so the scripted cuts inside a chunk, where no stitching happens, serve as a reference. At these cuts, the loudness jump is 6.43\,dB for \method{} and 6.63\,dB for \hthree{}. At chunk boundaries, \method{} stays close to this reference (7.55\,dB), whereas \hthree{}, which shares our backbone but carries no audio across chunks, rises to 11.10\,dB. We therefore believe that the audio memory keeps the acoustic conditions and the speech continuous across chunk boundaries.}

\begin{table}[htbp]
\centering
\caption{{\textbf{Boundary-sensitive audio measurements on \bench{}} (270 chunk boundaries, lower is better). \textbf{Bold}: best. \underline{Underline}: second best. Video-only methods are omitted.}}
\label{tab:boundary_measures}
\small
\begin{tabular}{lcccc}
\toprule
Method & Loudness jump (dB) & Spectral jump (dB) & Silence gap (s) & Cut-off words \\
\midrule
JavisDiT++ & 11.52 & 14.92 & \underline{0.053} & 77.8\% \\
LTX2.3 & 9.59 & \textbf{7.23} & 0.104 & \underline{12.7\%} \\
LTX2.5 & 9.97 & 8.79 & 0.091 & 17.6\% \\
JoyAI-Echo1.5 & \underline{9.57} & 13.42 & 0.071 & 41.2\% \\
\hthree{} & 11.10 & 10.45 & 0.074 & 33.7\% \\
\rowcolor{gray!15}
\method{} (Ours) & \textbf{7.55} & \underline{7.38} & \textbf{0.031} & \textbf{12.4\%} \\
\bottomrule
\end{tabular}
\end{table}

\subsection{{Boundary-Focused Listening Tests}}
\label{app:boundary_listening}

\begin{figure}[htbp]
  \centering
  \includegraphics[width=\linewidth]{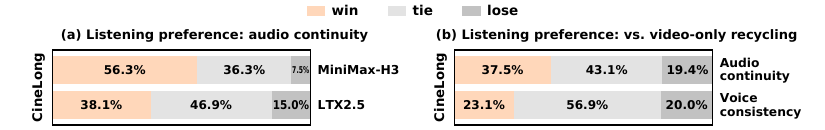}
  \caption{{\textbf{Boundary-focused listening preferences.}
  (a) Comparisons with MiniMax-H3 and LTX2.5.
  (b) Comparison with video-only recycling.
  Each comparison contains 160 cases.
  Win and lose are relative to \method{}.}}
  \label{fig:appendix_listening}
\end{figure}

{The CLAP-based Audio Continuity metric measures whether the acoustic scene continues across a chunk boundary, but not whether the transition sounds natural to a listener. We therefore ran listening tests that isolate the chunk boundaries. Each item is a pair of 6-second audio clips centred on the same chunk boundary of the same script, generated by two methods and played without video. Participants choose the clip with the more natural transition at the boundary (audio continuity). For the comparison with video-only recycling, they also choose the clip in which the speaker sounds more like the same person before and after the boundary (voice consistency). The options are left, similar, and right. 20 participants took part, and each comparison received 160 judgments (Figure~\ref{fig:appendix_listening}).}

{For audio continuity, \method{} is preferred over \hthree{} in 56.3\% of the judgments and loses in 7.5\%, and it is preferred over LTX2.5 in 38.1\% and loses in 15.0\%. \hthree{} carries only the last frame of the preceding chunk into the next one, while LTX2.5 continues from the audio-visual tail of the preceding chunk. Against video-only recycling, AVER is preferred in 37.5\% and loses in 19.4\% for audio continuity, while the two are judged on par for voice consistency (23.1\% vs.\ 20.0\%, with 56.9\% judged similar). We therefore believe that recycling audio errors improves the perceived continuity at chunk boundaries without an audible cost in voice consistency.}

\subsection{{Supplementary Long-Horizon Benchmark}}
\label{app:supp_bench}

{To test robustness beyond the 144\,s chains of \bench{}, we wrote 15 original scripts in 5 domains (drama, nature documentary, interview/podcast, sports/fitness, and travel vlog), with 10 chains of 20 chunks (288\,s) and 5 chains of 30 chunks (431\,s), 350 chunks in total. The scripts contain 80 character re-entries and 35 location re-entries after absences of 72--359\,s, 75 of which exceed the longest training video (148\,s). All methods are run and evaluated with the same protocol as on \bench{}, and Subject Recall and Background Recall are scored by Gemini 3.1 Pro (Table~\ref{tab:supp_bench}).}

\begin{table*}[t]
\centering
\caption{{\textbf{Results on the supplementary long-horizon benchmark} (15 scripts of 20 and 30 chunks, one generation seed). \textbf{Bold}: best. \underline{Underline}: second best. $\dagger$: video-only. --: not applicable. Each value averages the scripts where the metric is defined. For LTX2.5, whose chunks contain no detected cuts, shots for Subject Recall are located by the scripted shot start times.}}
\label{tab:supp_bench}
\resizebox{\textwidth}{!}{%
\begin{tabular}{l cccccc cccc c}
\toprule
& \multicolumn{6}{c}{\textbf{Cross-shot Consistency}}
& \multicolumn{4}{c}{\textbf{Script Adherence}}
& \multirow{2}{*}{\textbf{LSE-C$\uparrow$}} \\
\cmidrule(lr){2-7}\cmidrule(lr){8-11}
\textbf{Method}
& BGR$\uparrow$ & SBR$\uparrow$ & VC$\uparrow$ & AC$\uparrow$ & LJ$\downarrow$ & SG$\downarrow$
& S-MLLM$\uparrow$ & Cut F1$\uparrow$ & SPR$\uparrow$ & CLIP$\uparrow$
& \\
\midrule
ShotStream$^\dagger$ \citep{luo2026shotstream}
& 1.99 & 2.70 & -- & -- & -- & --
& 1.747 & -- & -- & 0.229
& -- \\
StoryMem$^\dagger$ \citep{li2025storymem}
& 2.10 & 2.86 & -- & -- & -- & --
& 3.079 & -- & -- & 0.254
& -- \\
\midrule
JavisDiT++ \citep{liu2026javisdit++}
& \underline{2.32} & 3.07 & 0.304 & 0.227 & 10.33 & \textbf{0.034}
& 2.085 & -- & 0.021 & 0.257
& 0.67 \\
LTX2.3 \citep{hacohen2026ltx2}
& 1.83 & 3.03 & 0.300 & \textbf{0.449} & 13.05 & 0.168
& 2.383 & -- & 0.859 & 0.239
& 2.06 \\
LTX2.5 \citep{hacohen2026ltx2}
& 1.80 & 2.60 & \textbf{0.498} & 0.369 & 17.46 & 0.124
& 3.140 & 0.042 & 0.968 & 0.246
& 3.67 \\
JoyAI-Echo1.5 \citep{echovideo15_2026}
& 2.19 & 3.41 & \underline{0.472} & 0.239 & \textbf{8.02} & 0.057
& 3.133 & 0.245 & 0.965 & 0.246
& 3.43 \\
MiniMax-H3 \citep{minimax2026h3}
& 2.16 & \underline{3.95} & 0.417 & 0.235 & 15.27 & 0.136
& \underline{3.805} & \underline{0.755} & \underline{0.985} & \underline{0.258}
& \underline{4.16} \\
\rowcolor{gray!15}
\method{} (Ours)
& \textbf{3.91} & \textbf{4.76} & 0.427 & \underline{0.394} & \underline{8.99} & \underline{0.039}
& \textbf{4.223} & \textbf{0.949} & \textbf{0.991} & \textbf{0.265}
& \textbf{4.25} \\
\bottomrule
\end{tabular}}
\end{table*}

{\method{} achieves the best Background Recall, Subject Recall, S-MLLM, Cut F1, SPR, CLIP, and LSE-C, and ranks second on AC, LJ, and SG, where the best method differs from metric to metric. Compared with \hthree{}, which shares our backbone, it improves every metric. For the recall gains over \hthree{}, the paired-bootstrap 95\% confidence intervals are $[0.55, 1.07]$ for Subject Recall and $[1.34, 2.16]$ for Background Recall, and the gain holds in all 5 domains. Subject Recall stays high as absences grow: 4.90 for absences of 72--129\,s, 4.77 for 158--244\,s, and 4.67 for 288--359\,s. With 3 generation seeds (mean $\pm$ s.d.\ of the per-seed means), Subject Recall / Background Recall is $4.64 \pm 0.13$ / $3.87 \pm 0.13$ for \method{} and $3.75 \pm 0.24$ / $2.16 \pm 0.02$ for \hthree{}, and the per-seed 95\% confidence intervals of both gains exclude zero.}

\begin{figure*}[t]
  \centering
  \includegraphics[width=\linewidth]{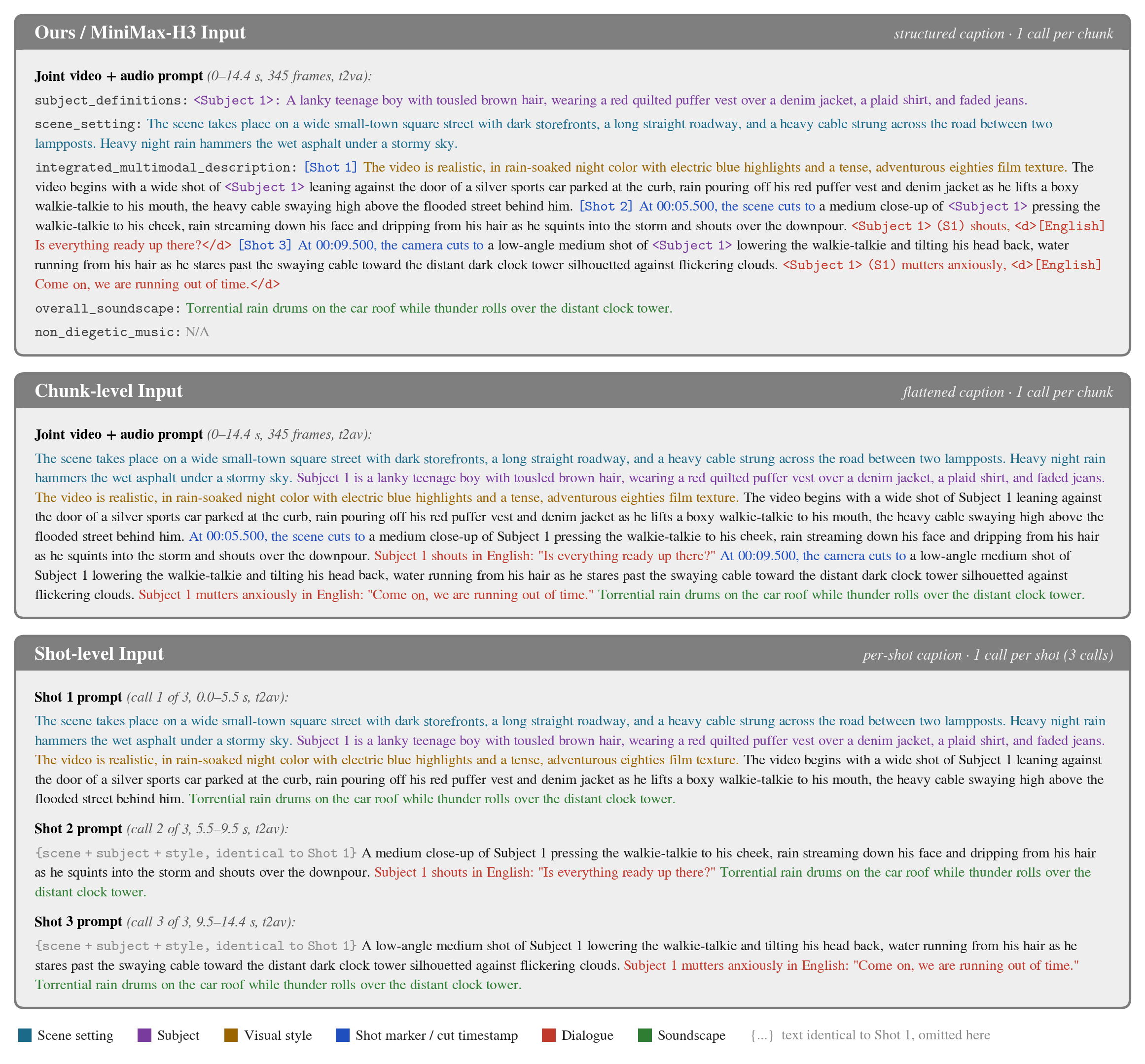}
\vspace{-10pt}
  \caption{\textbf{Input prompts for different generation granularities.}
  We show the first chunk of one evaluation case (14.4\,s, three shots, two dialogue lines).
  \textbf{Top:} Ours and MiniMax-H3 take the structured record verbatim, covering subject definitions,
  scene setting, the shot-by-shot description with \texttt{[Shot $k$]} markers and cut timestamps,
  speaker-tagged dialogue, soundscape, and music. The whole chunk is generated in a single call.
  \textbf{Middle:} Chunk-level baselines (LTX-2.5 and JoyAI-Echo1.5) receive
  the same content flattened into one paragraph, still in a single call. Cut timestamps are kept as
  text, but field boundaries and speaker tags are lost.
  \textbf{Bottom:} Shot-level baselines (JavisDiT++ shown; LTX-2.3, StoryMem, and ShotStream follow the
  same scheme) are called once per shot. Each call repeats the shared context and describes only its
  own shot, without cut timestamps or information about other shots. The repeated prefix of Shots~2
  and~3 is collapsed into a gray \texttt{\{\ldots\}} for display only; each call receives the full text.
  Colors mark the scene setting, subjects, visual style, shot markers and cut timestamps, dialogue,
  and soundscape.}
  \label{fig:prompt_formats}
\end{figure*}

\subsection{Prompt Formats for Evaluation}

All methods are driven by the same structured chunk annotations (Figure~\ref{fig:prompt_formats}).
Baseline prompts are derived from the annotated fields by deterministic concatenation, without
re-paraphrasing, and are kept within each model's text-encoder budget. Depending on the native input
granularity of each generator, we use three prompt formats.

\paragraph{Structured chunk prompts.}
Ours and MiniMax-H3 consume the structured record verbatim. This includes the subject definitions,
the scene setting, and the shot-by-shot integrated multimodal description, where each shot is marked
by \texttt{[Shot $k$]} and its cut timestamp. It also includes speaker-tagged dialogue enclosed in
\texttt{\textless{}d\textgreater{}} tags, the overall soundscape, and non-diegetic music. Each chunk
is generated in a single call. MiniMax-H3 generates the first chunk from text alone. For every later
chunk, it only conditions on the last frame of the preceding chunk, with the official first-frame
reference line prepended to the prompt. Ours additionally reads keyframes retrieved from its memory.

\paragraph{Flattened chunk prompts.}
LTX-2.5 and JoyAI-Echo1.5 also generate one chunk per call, but they accept
only free-form text. We therefore flatten the record into a single paragraph. The scene setting,
subject definitions, and visual style come first, and entity tags such as
\texttt{\textless{}Subject 1\textgreater{}} become plain ``Subject 1''. Each shot boundary is
verbalized with its timestamp (e.g., ``At 00:05.500, the scene cuts to \ldots''). Dialogue is
rewritten as quoted speech with its speaker and language, and the soundscape and music descriptions
are appended once at the end. Both models receive the same text prompt but use different forms
of cross-chunk context: LTX-2.5 extends a video prefix, whereas JoyAI-Echo1.5 uses memory
reference slots.

\paragraph{Per-shot prompts.}
JavisDiT++, LTX-2.3, StoryMem, and ShotStream generate one shot per call, so each chunk is split into
one prompt per shot. Every per-shot prompt repeats the scene setting, subject definitions, and visual
style, followed by the description of that shot alone. Cut timestamps are dropped, since shot
boundaries are placed by the scheduler rather than generated by the model. For the audio-video
models, the prompt also carries the shot's own dialogue and the chunk soundscape; JavisDiT++ generates
each shot independently, whereas LTX-2.3 extends the previous shot through a video prefix. For the
video-only models, dialogue and sound descriptions are removed and only the speech action is kept
(e.g., ``Subject 1 shouts.''). StoryMem conditions later shots on keyframes from its memory bank,
and ShotStream further prepends a condensed caption of the whole chunk, followed by a
\texttt{shot\{$k$\}:} tag, to each per-shot prompt.

\end{document}